\documentclass[11pt]{article}
\usepackage[margin=1in]{geometry}
\usepackage[T1]{fontenc}
\usepackage{lmodern}
\usepackage{amsmath,amssymb,amsthm,mathtools}
\usepackage{enumitem}
\usepackage{microtype}
\usepackage{authblk}
\usepackage[round,authoryear]{natbib}
\usepackage{graphicx}
\usepackage{booktabs}
\usepackage[table]{xcolor}
\definecolor{oursblue}{RGB}{232,242,252}
\usepackage{algorithm}
\usepackage{algpseudocode}
\usepackage[colorlinks=true,linkcolor=blue,citecolor=blue,urlcolor=blue]{hyperref}
\newtheorem{definition}{Definition}[section]
\newtheorem{theorem}[definition]{Theorem}
\newtheorem{lemma}[definition]{Lemma}

\theoremstyle{remark}

\newcommand{\Hcal}{\mathcal H}

\theoremstyle{definition}
\newtheorem{assumption}{Assumption}

\providecommand{\Xcal}{\mathcal{X}}
\providecommand{\Hcal}{\mathcal{H}}

\providecommand{\Gcal}{\mathcal{G}}
\providecommand{\Acal}{\mathcal{A}}
\providecommand{\Bcal}{\mathcal{B}}
\title{Turning Predictors into Generators via Constructed Feedback}
\author{Jiaxun Li, Ambuj Tewari}
\affil{Department of Statistics, University of Michigan}
\affil{\texttt{\{jasonli, tewaria\}@umich.edu}}
\date{\today}
\begin{document}
\maketitle
\begin{abstract}
Can we turn predictors into generators? We study online generation from positive-only demonstrations without feedback on generated outputs. Labeling generated proposals as $0$ and demonstrations as $1$ creates an artificial source-discrimination task that yields black-box reductions with provable regret bounds. Empirically, on combinatorial design benchmarks and spatial species-location generation, our reduction suppresses false high-confidence modes where positive-only updates fail, performing comparably to specialized generative models.
\end{abstract}

\section{Introduction}

In many machine learning settings, predictive models for evaluating candidates are readily available, while using them to propose new, valid candidates remains challenging: In scientific design, testing a new candidate can require
costly experiments; in species distribution modeling, observed
presences are available, but confirming a proposed location requires
further investigation \citep{trabucco2021conservative,cole2023sinr}.
In settings like these, we may have a predictor and a stream of valid
demonstrations, yet receive no feedback on whether our own generated
outputs are valid. This raises a basic question:  \emph{how can predictive capability be turned into generative capability using demonstrations alone?}

Having an accurate predictor is not enough on its own.
Searching for high-scoring inputs tends to exploit blind spots in the
model, a well-known difficulty in offline model-based optimization
\citep{trabucco2021conservative}.
Updating the predictor on incoming demonstrations does not
automatically fix this either, since raising scores on observed
positives need not improve how the model ranks unseen candidates.

We study this through \emph{no-regret generation} \citep{LRT26},
building on recent work on generation from examples without
distributional assumptions
\citep{KM24,li2024generationlenslearningtheory}.
Rather than asking a learner to recover an underlying target
distribution, generation regret compares the cumulative validity of
its proposals with that of the demonstrations, as judged by a
reference class of hypotheses.
Our approach turns generation into an online prediction problem using
constructed source labels: In each round, the learner proposes a fresh,
high-scoring candidate and labels it \(0\), while labeling the
incoming demonstration \(1\).
Feeding these source-labeled pairs to an online predictor shapes
future proposals without verified negatives or output feedback.

Our theory rests on two results.
First, we give a two-copy reduction whose generation regret is at most
twice the underlying prediction regret plus the cumulative error from
approximate score maximization; any no-regret predictor therefore
yields a no-regret generator whenever this selection error is
sublinear.
Second, we show that a weak realizable prediction guarantee
already suffices: predicting correctly at least once on every
realizable sequence of a known length \(C\)---a sequential condition,
distinct from standard distributional weak learning---implies
no-regret generation in both the realizable and agnostic settings.
Both results give explicit constructions that separate the role of
prediction from the computational problem of finding high-scoring
candidates.

We test the framework across three domains.
On NAS-Bench-201 \citep{dong2020nasbench201} and fluorescent protein
design, the same reduction turns several distinct predictors into
generators with performance comparable to generative baselines. We also use
ablation study to isolate the roles of constructed negative labels, the
two-copy construction, and proposal selection.
On GeoPlant \citep{picek2024geoplant}, we adapt pretrained SINR spatial
predictors \citep{cole2023sinr} online using only positive
demonstrations.
Across 20 species, our reduction achieves the lowest mean distance to
held-out occurrences among the matched-data methods we compare.
The spatial trajectories highlight two failure modes---persistent
errors in the initial predictor and degradation under positive-only
updates---and show how the reduction helps mitigate them.
Our theory and experiments suggest that predictors can serve as a
general resource for generation, even without verified negatives or
feedback on generated outputs.

\subsection{Related Work}

\paragraph{Learning theory.}
Our results builds on classical online learning, where mistake bounds
and regret guarantees govern sequential prediction
\citep{littlestone1988learning,BDPS}; specifically, our
weak-prediction construction adapts the correction-schedule
technique of \citet{BDPS}.
On the generative side, a recent line of work studies generation
from examples without trying to recover a target distribution.
\citet{KM24} introduced language generation in the limit and showed
that generation can succeed even when identification fails.
\citet{li2024generationlenslearningtheory} developed a broader
learning-theoretic framework for generation, and \citet{LRT26}
proposed no-regret generation, linking it to online learnability.
Here, we give explicit reductions within this framework that convert
prediction guarantees into generation guarantees: a two-copy
reduction with a direct regret bound, and a construction starting
from weak realizable prediction.

\paragraph{Related algorithmic ideas.}
Using constructed labels to contrast observed data with
self-generated candidates is a familiar idea across several areas.
In the context of learning from satisfying assignments,
\citet{de2015learning} construct artificial negative examples
by sampling from the positive region of an online predictor.
More recently, \citet{kalavasis2026pac} adopt a similar idea
using an offline ERM oracle for PAC learning to sample.
Both approaches rely on the artificially labeled examples being
genuinely negative with high probability.
In contrast, our reduction requires no such guarantee on the
correctness of constructed labels.

\citet{bousquet2020synthetic} connect sequential synthetic data
generation to online learning through constructed binary labels,
though their setup relies on discriminator feedback and aims to
match a target distribution.
In offline model-based optimization, Conservative Objective Models
push down predicted scores on model-optimized candidates while
fitting observed objective values \citep{trabucco2021conservative}.
Similarly, SPIN trains a language model to tell human
demonstrations apart from its own generated responses without extra
preference annotations \citep{chen2024selfplay}.
Contrasting demonstrations against self-generated outputs, or
suppressing high-scoring proposals, is therefore not new on its
own.
We instead turn this mechanism into a general, black-box
prediction-to-generation reduction that operates online from
demonstrations alone, with no validity feedback on generated
outputs.
To our knowledge, this is the first such reduction to yield an
explicit generation-regret bound in terms of prediction regret and
approximate-maximization error, with no distributional assumptions
on the demonstration sequence.

\section{Preliminaries}
\label{sec:source}

We study two online games on a common example space \(\Xcal\) and a
nonempty hypothesis class \(\Hcal\subseteq\{0,1\}^{\Xcal}\). In the
generation game, the algorithm outputs an example and then observes a
demonstration. In the prediction game, the algorithm receives an example,
predicts its label, and then observes the label. In both games, \(t\)
denotes the current round and \(T\) the horizon at which we evaluate
performance. 

Throughout, generators and predictors are deterministic and anytime,
so their rules do not depend on the evaluation horizon \(T\).
For a set \(E\), write \(E^\star\) for the set of finite sequences
over \(E\), including the empty sequence.

\subsection{Generation}
\label{sec:prelim-generation}

We use the language generation setting of \citet{KM24} and the no-regret criterion of \citet[Section~2]{LRT26}. We follow the generator-first
round order of \citet{KPR}.

Let \(\Xcal\) be countable. Each \(h\in\Hcal\) represents a language
whose valid examples form its support,
$$
    \operatorname{supp}(h)=\{x\in\Xcal:h(x)=1\}.
$$
For generation, we adopt the uniformly unbounded support assumption
of~\citet[Assumption~1]{LRT26}: every \(h\in\Hcal\) has infinite
support. Thus every target language contains a fresh valid example
after any finite sequence of demonstrations.

Write $x_{1:t-1} = (x_1, \dots, x_{t-1})$ for the ordered history of demonstrations before round $t$,
with \(x_{1:0}\) the empty history. We also treat $x_{1:t-1}$ as a set whenever the meaning is clear.

\begin{definition}[Generator]
\label{def:generator}
A \emph{generator} is a map \(\Gcal\colon\Xcal^\star\to\Xcal\)
that assigns to every finite history of distinct demonstrations
\(x_{1:t-1}\), including the empty history, a fresh example
\(\Gcal(x_{1:t-1})\in \Xcal\setminus x_{1:t-1}\).
\end{definition}

\begin{definition}[Generation game]
\label{def:generation-game}
On each round \(t\ge 1\), the generator and the adversary move in the
following order.
\begin{enumerate}
    \item Given \(x_{1:t-1}\), the generator outputs
    \(\widehat{x}_t=\Gcal(x_{1:t-1})\in \Xcal\setminus x_{1:t-1}\).
    \item After observing \(\widehat{x}_t\), the adversary reveals a
    demonstration \(x_t\in \Xcal\setminus x_{1:t-1}\).
\end{enumerate}

A play is \emph{realizable} if a single \(h^\star\in\Hcal\) satisfies
\(h^\star(x_t)=1\) on every round of the play. In the \emph{agnostic}
setting, the demonstrations may be any sequence of distinct examples.
\end{definition}
We highlight the fact that the generator receives no label indicating whether its output is valid.
The adversary may choose \(x_t=\widehat{x}_t\), and generated examples
may repeat until they appear as demonstrations.
\begin{definition}[Generation mistakes and regret]
\label{def:generation-regret}
Fix a generator \(\Gcal\) and a horizon \(T\ge 1\).
In the realizable setting, the generator makes a mistake whenever its
output \(\widehat{x}_t\) falls outside the target language. Its
worst-case realizable mistake count is
$$
    M_T^{\mathrm{gen}}(\Gcal)
    =
    \sup_{h^\star\in\Hcal}
    \ \sup_{\substack{x_{1:T}\subseteq\operatorname{supp}(h^\star)\\
                      x_1,\ldots,x_T\ \mathrm{distinct}}}
    \sum_{t=1}^T \bigl(1-h^\star(\widehat{x}_t)\bigr).
$$

In the agnostic setting, we compare the number of demonstrations
accepted by \(h\) with the number of generated examples accepted by
the same \(h\). The worst-case agnostic regret is
$$
    R_T^{\mathrm{gen}}(\Gcal)
    =
    \sup_{\substack{x_{1:T}\subseteq\Xcal\\
                    x_1,\ldots,x_T\ \mathrm{distinct}}}
    \ \sup_{h\in\Hcal}
    \sum_{t=1}^T \bigl(h(x_t)-h(\widehat{x}_t)\bigr).
$$
We say that \(\Gcal\) achieves \emph{realizable no-regret generation}
if \(M_T^{\mathrm{gen}}(\Gcal)=o(T)\), and \emph{agnostic no-regret
generation} if \(R_T^{\mathrm{gen}}(\Gcal)=o(T)\).
\end{definition}

\subsection{Prediction}
\label{sec:prelim-prediction}

We use the online binary prediction setting of
\citet[Chapter~21]{SSBD14}.
The example space \(\Xcal\) and hypothesis class \(\Hcal\) are the
same as in the generation game. Each \(h\in\Hcal\) assigns a label
\(h(x)\in\{0,1\}\) to each example \(x\in\Xcal\).

Let \(\mathcal Z=\Xcal\times\{0,1\}\) be the space of labeled examples.
Write \(S_{t-1}=((x_1,y_1),\ldots,(x_{t-1},y_{t-1}))\) for the
labeled history before round \(t\), with \(S_0\) being the empty history.

\begin{definition}[Predictor]
\label{def:predictor}
A \emph{predictor} is a map
\(\Acal\colon\mathcal Z^\star\times\Xcal\to[0,1]\).
Given a labeled history \(S_{t-1}\), it assigns to each \(x\in\Xcal\)
the score \(p_t(x)=\Acal(S_{t-1},x)\). 
A predictor is \emph{binary} if its predictions lie in \(\{0,1\}\).
In this case, we also write \(a_t(x)=\Acal(S_{t-1},x)\) for its
predicted label.
\end{definition}

For a predictor, we have two operations: we can either query it at a fixed history, leaving its state unchanged; or we can update its state by appending 
a labeled example to $S_{t-1}$. 
By convention, in our study, predictors output binary labels \(a_t(x_t)\in\{0,1\}\)
in the realizable setting and scores \(p_t(x_t)\in[0,1]\) in the
agnostic setting.

\begin{definition}[Prediction game]
\label{def:prediction-game}
On each round \(t\ge 1\), the predictor and the adversary move in the
following order.
\begin{enumerate}
    \item The adversary presents an example \(x_t\in\Xcal\).
    \item Given \(S_{t-1}\) and \(x_t\), the predictor outputs
    a score \(p_t(x_t)\) or a label $a_t(x_t)$.
    \item The adversary reveals the label \(y_t\in\{0,1\}\), and
    the predictor appends \((x_t,y_t)\) to its history.
\end{enumerate}

In the \emph{realizable} setting, there exists a single
\(h^\star\in\Hcal\) such that \(y_t=h^\star(x_t)\) on every round.
In the \emph{agnostic} setting, the labeled examples may form any
sequence in \(\mathcal Z\). 
\end{definition}
Note that although demonstrations in the generation game are distinct, instances
in the prediction game may repeat.

\begin{definition}[Prediction mistakes and regret]
\label{def:prediction-regret}
Fix a predictor \(\Acal\) and a horizon \(T\ge 1\).
In the realizable setting, a binary predictor makes a mistake whenever
its prediction \(a_t(x_t)\) differs from the label \(y_t\). Its
worst-case realizable mistake count is
$$
    M_T^{\mathrm{pred}}(\Acal)
    =
    \sup_{\substack{S_T\subseteq\mathcal Z\\
                    \exists\,h^\star\in\Hcal:\;
                    h^\star(x_t)=y_t\ \mathrm{for\ every\ }t}}
    \sum_{t=1}^T \mathbf{1}\{a_t(x_t)\ne y_t\}.
$$

In the agnostic setting, we compare the predictor's cumulative
absolute loss with the number of mistakes made by \(h\) on the same
sequence. For any predictor, the worst-case agnostic regret is
$$
    R_T^{\mathrm{pred}}(\Acal)
    =
    \sup_{S_T\subseteq\mathcal Z}
    \ \sup_{h\in\Hcal}
    \sum_{t=1}^T
    \bigl(\lvert p_t(x_t)-y_t\rvert
          -\mathbf{1}\{h(x_t)\ne y_t\}\bigr).
$$
We say that a binary predictor \(\Acal\) achieves \emph{realizable
no-regret prediction} if \(M_T^{\mathrm{pred}}(\Acal)=o(T)\).
A predictor achieves \emph{agnostic no-regret prediction} if
\(R_T^{\mathrm{pred}}(\Acal)=o(T)\).
\end{definition}

Table~\ref{tab:generation-prediction} summarizes the two frameworks. 
\begin{table}[htbp]
\centering
\caption{Generation and prediction at round \(T\). In both games,
\(h\in\Hcal\) is a comparator and \(h^\star\in\Hcal\) denotes a
hypothesis that realizes the sequence.}
\label{tab:generation-prediction}
\small
\renewcommand{\arraystretch}{1.3}
\begin{tabular}{@{}p{0.20\linewidth}p{0.36\linewidth}p{0.36\linewidth}@{}}
\hline
& \textbf{Generation \(\Gcal\)} & \textbf{Prediction \(\Acal\)} \\
\hline

Observe at round \(t\)
& \
& Instance \(x_t\) \\

Output
& Fresh point \(\widehat{x}_t\)
& Score \(p_t(x_t)\) or label \(a_t(x_t)\) \\

Receive
& Fresh demonstration \(x_t\)
& Label \(y_t\) \\
\hline
Realizability
& \(h^\star(x_t)=1\) for every \(t\).
& \(h^\star(x_t)=y_t\) for every \(t\). \\

Mistakes on a realizable sequence
& \(\displaystyle\sum_{t=1}^T
    \bigl(1-h^\star(\widehat{x}_t)\bigr)\)
& \(\displaystyle\sum_{t=1}^T
    \mathbf{1}\{a_t(x_t)\ne y_t\}\) \\

Worst-case realizable mistakes
& \(M_T^{\mathrm{gen}}(\Gcal)\)
& \(M_T^{\mathrm{pred}}(\Acal)\) \\
\hline
Regret against \(h\) on any sequence
& \(\displaystyle\sum_{t=1}^T
    \bigl(h(x_t)-h(\widehat{x}_t)\bigr)\)
& \(\displaystyle\sum_{t=1}^T
    \bigl(\lvert p_t(x_t)-y_t\rvert
    -\lvert h(x_t)-y_t\rvert\bigr)\) \\
Worst-case agnostic regret
& \(R_T^{\mathrm{gen}}(\Gcal)\)
& \(R_T^{\mathrm{pred}}(\Acal)\) \\
\hline
\end{tabular}
\end{table}

\subsection{Connecting prediction to generation}
\label{sec:connecting}
Our general approach to converting a predictor into a generator is
as follows. We maintain several copies of a predictor and carefully
choose when and how to update each copy. We assign weights to these
copies and combine their predictions into a weighted average score
for each point. We then select a fresh point whose score is maximal
or nearly maximal as the generated point.

This approach raises two challenges. First, the generation game
provides no feedback on whether a generated point is valid, whereas
updating a predictor requires a labeled example. Second, selecting
a generated point requires maximizing, or approximately maximizing,
the score over all fresh points in the example space.

For the first problem, after each round we assign constructed label
\(0\) to the generated point \(\widehat{x}_t\) and label \(1\) to the
demonstration \(x_t\). We can think of this as a source-discrimination
task: The predictors distinguish generated points from demonstrations,
while the generator selects points with high scores so that they
appear to the predictors to be demonstrations.
This interaction is analogous to the generator--discriminator game
in generative adversarial networks \citep{goodfellow2014generative}.
The key observation is that any comparator \(h\) that accepts
demonstrations more often than generated points also performs well
on this artificial prediction task. We exploit this connection
to bound generation regret using prediction regret.

For the second problem, we assume we have access to the following approximation rule:

\begin{assumption}
\label{ass:approx-max}
Fix a sequence of nonnegative tolerances $(\varepsilon_t)_{t\ge 1}$.
We have access to a deterministic selection rule that, on round $t$,
given $f_t$ and the history $x_{1:t-1}$, returns a point
$\widehat{x}_t \in U_t := \Xcal \setminus \{x_1,\ldots,x_{t-1}\}$
satisfying
\[
    f_t(\widehat{x}_t)
    \ge \sup_{x \in U_t} f_t(x) - \varepsilon_t.
\]
\end{assumption}

\begin{figure}[t]
    \centering
    \includegraphics[width=0.8\linewidth]{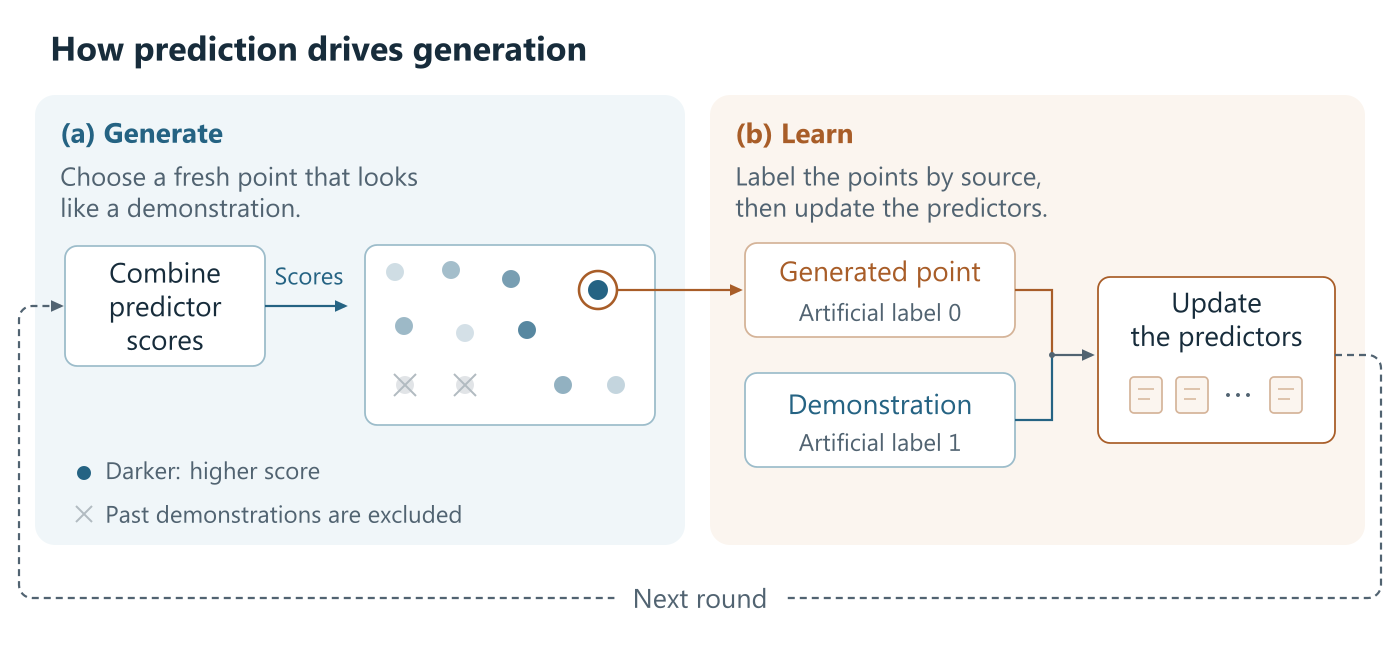}
    \caption{From prediction to generation.
    The generator combines predictor scores to select a fresh point.
    The generated point and the demonstration receive constructed
    labels \(0\) and \(1\), respectively, which guide learning
    for subsequent rounds.}
    \label{fig:prediction-to-generation-mechanism}
\end{figure}

Since the demonstration $x_t$ also belongs to $U_t$,
Assumption~\ref{ass:approx-max} gives
$f_t(x_t)-f_t(\widehat{x}_t)\le \varepsilon_t$.
Write $E_T := \sum_{t=1}^T \varepsilon_t$.
Setting $\varepsilon_t=0$ requires the rule to return an exact maximizer.
We account for the cost of this rule separately from predictor queries
and updates. The whole route is described by Figure~\ref{fig:prediction-to-generation-mechanism}

% In the document:

\section{From Prediction to Generation}
\subsection{From Agnostic Prediction to Generation}
\label{sec:agnostic-reduction}

We first give a simple way of converting an agnostic predictor into a generator using only
two copies of the predictor. This conversion is also implemented in few experiment settings in Section~\ref{sec:experiments}.

\begin{theorem}[Agnostic prediction to generation]
\label{thm:two-copy}
Fix a hypothesis class \(\mathcal H\). For any predictor \(\Acal\), there is a
generator \(\Gcal\) using two copies of \(\Acal\) such that
$$
    R_T^{\mathrm{gen}}(\Gcal)
    \le 2R_T^{\mathrm{pred}}(\Acal)+E_T
    \qquad\text{for every }T\ge1,
$$
where both regrets are measured with respect to \(\mathcal H\).
In particular, if \(R_T^{\mathrm{pred}}(\Acal)=o(T)\) and
\(E_T=o(T)\), then \(\Gcal\) achieves agnostic no-regret generation.
\end{theorem}
Our algorithm is as follows: 
Initialize two copies \(\Acal_1,\Acal_2\) with empty labeled
histories. Before round \(t\), let \(p_{1,t}(x)\) and \(p_{2,t}(x)\)
denote their scores at \(x\). Their average score is
$$
    \overline p_t(x)
    =\frac{p_{1,t}(x)+p_{2,t}(x)}2.
$$

On each round \(t\), the generator proceeds as follows.
\begin{enumerate}
    \item Apply the selection rule from
    Assumption~\ref{ass:approx-max} with
    \(f_t=\overline p_t\), and output the selected fresh point
    \(\widehat{x}_t\).

    \item Observe the fresh demonstration \(x_t\).

    \item Choose which copy receives the generated point:
    $$
        i_t=
        \begin{cases}
            1,
            &p_{1,t}(\widehat{x}_t)-p_{2,t}(x_t)
             \ge
             p_{2,t}(\widehat{x}_t)-p_{1,t}(x_t),\\
            2,
            &\text{otherwise}.
        \end{cases}
        \qquad
        j_t=3-i_t.
    $$

    \item Update \(\Acal_{i_t}\) on
    \((\widehat{x}_t,0)\), and update \(\Acal_{j_t}\) on
    \((x_t,1)\).
\end{enumerate}

The intuition is that each generation round involves two examples,
\(\widehat{x}_t\) and \(x_t\), whereas each prediction round processes
one example. We therefore maintain two predictor copies, assigning
one example to each. With constructed labels \(0\) for
\(\widehat{x}_t\) and \(1\) for \(x_t\), there are two possible assignments:
$$
\begin{array}{c|c}
    \text{Assignment} & \text{Combined prediction loss}\\ \hline
    \Acal_1 \gets (\widehat{x}_t,0),\;
    \Acal_2 \gets (x_t,1)
    & 1+p_{1,t}(\widehat{x}_t)-p_{2,t}(x_t)\\
    \Acal_2 \gets (\widehat{x}_t,0),\;
    \Acal_1 \gets (x_t,1)
    & 1+p_{2,t}(\widehat{x}_t)-p_{1,t}(x_t)
\end{array}
$$
The algorithm chooses the assignment with the larger loss.
The combined loss is therefore at least the average of the two,
$$
1+\overline p_t(\widehat{x}_t)-\overline p_t(x_t)
\ge 1-\varepsilon_t,
$$
where the inequality follows from Assumption~\ref{ass:approx-max}.
This lower bound is the key to the reduction: together with the
prediction regret guarantees of the two copies, it yields a bound
on generation regret, with an additional error of
\(\sum_{t=1}^T \varepsilon_t\).

\begin{proof}[Proof of Theorem~\ref{thm:two-copy}]
Fix a legal demonstration sequence and a comparator \(h\in\Hcal\).
Let \(L_t\) be the combined absolute loss of the two predictor copies
on the constructed labels assigned on round \(t\). Since copy \(i_t\)
receives \((\widehat{x}_t,0)\) and copy \(j_t\) receives \((x_t,1)\),
$$
\begin{aligned}
    L_t
    &=
    |p_{i_t,t}(\widehat{x}_t)-0|
    +|p_{j_t,t}(x_t)-1|\\
    &=
    1+p_{i_t,t}(\widehat{x}_t)-p_{j_t,t}(x_t).
\end{aligned}
$$
The assignment rule chooses the larger combined loss among the two
possible assignments. Hence
$$
\begin{aligned}
    L_t
    &=
    \max\left\{
        1+p_{1,t}(\widehat{x}_t)-p_{2,t}(x_t),
        1+p_{2,t}(\widehat{x}_t)-p_{1,t}(x_t)
    \right\}\\
    &\ge
    1+\overline p_t(\widehat{x}_t)-\overline p_t(x_t)\\
    &\ge 1-\varepsilon_t.
\end{aligned}
$$
The last inequality follows from the selection rule from Assumption~\ref{ass:approx-max}.

Let \(L_t(h)\) be the total loss of \(h\) on the same two artificially
labeled examples. Then
$$
\begin{aligned}
    L_t(h)
    &=
    |h(\widehat{x}_t)-0|+|h(x_t)-1|\\
    &=
    h(\widehat{x}_t)+1-h(x_t)\\
    &=
    1-\bigl(h(x_t)-h(\widehat{x}_t)\bigr).
\end{aligned}
$$
Combining this identity with \(L_t\ge 1-\varepsilon_t\) gives
$$
    h(x_t)-h(\widehat{x}_t)
    =1-L_t(h)
    \le L_t-L_t(h)+\varepsilon_t.
$$
Thus the generation regret on each round is at most the combined
prediction regret of the two copies, plus the selection error.

To bound the cumulative prediction regret, let \(r_t^{(i)}(h)\) be the prediction regret of copy \(i\)
relative to \(h\) on round \(t\). Then
$$
    L_t-L_t(h)=r_t^{(1)}(h)+r_t^{(2)}(h).
$$
From the property of the predictor, we have
$$
    \sum_{t=1}^T r_t^{(i)}(h)
    \le R_T^{\mathrm{pred}}(\Acal),
    \qquad i\in\{1,2\}.
$$
Although the assignments depend on both copies' predictions, this
guarantee applies to each copy's resulting labeled sequence because
prediction regret is bounded uniformly over all labeled sequences.

Summing the per-round generation bound now yields
$$
\begin{aligned}
    \sum_{t=1}^T
    \bigl(h(x_t)-h(\widehat{x}_t)\bigr)
    &\le
    \sum_{t=1}^T
    \bigl(r_t^{(1)}(h)+r_t^{(2)}(h)\bigr)
    +\sum_{t=1}^T\varepsilon_t\\
    &\le 2R_T^{\mathrm{pred}}(\Acal)+E_T.
\end{aligned}
$$
Taking the suprema over comparators and legal demonstration
sequences proves the theorem.
\end{proof}

\subsection{From Weak Realizable Prediction to Generation}
\label{sec:realizable-reduction}

We now provide a more surprising result: we can start with a binary predictor under a weaker assumption:
there is a known number of rounds within which it must make at
least one correct prediction on every realizable sequence.
The predictor do not need to have a sublinear mistake bound.

We first show that this weak predictor can be turn to a successful realizable predictor. We then maintain many copies of this predictor that 
simulate all possible correction schedules. Finally, we assign weights to these copies to obtain a generator. Different weight updates will give realizable and agnostic
generation guarantees. We present the main results and algorithm here and leave it the whole proof into Appendix~\ref{app:weak-proof}

Let \(\Acal\) be a binary predictor. Suppose a known integer
\(C\ge1\) satisfies
$$
    M_C^{\mathrm{pred}}(\Acal)<C.
$$
This is a weak requirement: \(\Acal\) need only make one correct
prediction on every realizable sequence of length \(C\), and
may be wrong on all remaining \(C-1\) examples. We do not assume
that \(\Acal\) itself has a sublinear mistake bound.

\begin{theorem}[Weak realizable prediction to generation]
\label{thm:weak-generation}
Fix a hypothesis class \(\mathcal H\). Suppose that an online
predictor \(\Acal\) satisfies \(M_C^{\mathrm{pred}}(\Acal)<C\)
on \(\mathcal H\) for some integer \(C\ge2\), and let \(d=C-1\).
Then we can construct deterministic anytime generators
\(\Gcal_{\mathrm{real}}\) and \(\Gcal_{\mathrm{agn}}\) for
\(\mathcal H\) such that, for every \(T\ge1\),
$$
\begin{aligned}
    M_T^{\mathrm{gen}}(\Gcal_{\mathrm{real}})
    &\le
    c_{\mathrm r}\,d\log\left(1+\frac Td\right)
    +\frac{E_T}{2\log(3/2)},\\
    R_T^{\mathrm{gen}}(\Gcal_{\mathrm{agn}})
    &\le
    c_{\mathrm a}\sqrt{dT\log(T+1)}+E_T,
\end{aligned}
$$
where \(c_{\mathrm r}\) and \(c_{\mathrm a}\) are universal
constants, and all mistake and regret bounds are with respect
to \(\mathcal H\).
In particular, if \(E_T=o(T)\), these generators achieve
realizable and agnostic no-regret generation, 
respectively.
\end{theorem}

When \(C=1\), the predictor makes no mistakes, and we can construct
a generator with zero regret. We handle this case separately at
the end of the proof.

We first outline
the algorithms and then analyze their guarantees.
Throughout this section, logarithms are natural.

% Replacement for the supplied algorithm-and-proof passage.
% Uses the manuscript's existing macros, theorem environments, and labels.

\paragraph{Construction idea.}
The starting observation is that, if we knew a comparator's
labels, we could follow it with a copy of \(\Acal\) that requires
at most \(d\) corrections.

We do not know those labels, but a binary prediction has only one
possible correction: its complement. We therefore maintain an
expert for every possible schedule of at most \(d\) corrections.
Each schedule guesses both when to correct its copy and which of
the two points on that round to use. The proof shows that, for
every comparator, one of these experts nearly matches its
predictions on the generated points and demonstrations.
This idea follows the realizable-to-agnostic prediction approach
of~\citet[Section~3]{BDPS}.

The construction has two separate update mechanisms:
the experts' weights are updated using the constructed labels
\(0\) for generated points and \(1\) for demonstrations,
while their internal predictors are updated according to
the correction schedules.

\paragraph{The expert pool.}
We now describe how to construct the expert pool for a fixed
horizon \(T\). Since there are two points per rounds, each correction schedule has two information the rounds that need to be corrected and which point to be corrected. A correction schedule therefore consists of a set
\(S\subseteq\{1,\ldots,T\}\) of at most \(d\) correction rounds
and a map \(\sigma:S\to\{\mathrm{out},\mathrm{demo}\}\).
Here, \(\mathrm{out}\) selects the generated point and
\(\mathrm{demo}\) selects the demonstration.
The expert index set is
$$
    \mathcal I_{T,d}
    =\left\{
        (S,\sigma):
        S\subseteq\{1,\ldots,T\},\quad |S|\le d,\quad
        \sigma:S\to\{\mathrm{out},\mathrm{demo}\}
      \right\}.
$$
And the total number of experts is
$$
    K_T=|\mathcal I_{T,d}|
       =\sum_{j=0}^{\min\{d,T\}}\binom Tj2^j.
$$ 

Each expert \(i=(S,\sigma)\) maintains a copy of \(\Acal\).
Let \(a_t^i(x)\) denote this copy's prediction before round \(t\).
The expert supplies a score function \(e_t^i\), used to select
the generator's output and compute the expert's loss for its
weight update. The schedule controls both this score function
and the update to the internal copy:

\begin{itemize}
    \item If \(t\notin S\), the expert uses
    \(e_t^i(x)=a_t^i(x)\) and leaves its copy unchanged.

    \item If \(t\in S\), the expert uses
    \(e_t^i(x)=1-a_t^i(x)\).
    After \(\widehat{x}_t\) and \(x_t\) are available, it updates
    its copy on
    \(\bigl(\widehat{x}_t,1-a_t^i(\widehat{x}_t)\bigr)\)
    if \(\sigma(t)=\mathrm{out}\), or on
    \(\bigl(x_t,1-a_t^i(x_t)\bigr)\)
    if \(\sigma(t)=\mathrm{demo}\).
\end{itemize}

\paragraph{The algorithm.}
For a fixed horizon \(T\), perform the following steps on each
round \(t=1,\ldots,T\).
\begin{enumerate}
    \item \textbf{Combine the experts and generate.}
    Normalize the current weights and form
    $$
        q_t^i=\frac{w_t^i}{\sum_{j\in\mathcal I_{T,d}}w_t^j},
        \qquad
        p_t(x)=\sum_{i\in\mathcal I_{T,d}}q_t^i e_t^i(x).
    $$
    Apply the selection rule from Section~\ref{sec:connecting}
    with \(f_t=p_t\), and output the selected fresh point
    \(\widehat{x}_t\).

    \item \textbf{Observe the demonstration.}
    Receive \(x_t\) and compute each expert's scores
    \(e_t^i(\widehat{x}_t)\) and \(e_t^i(x_t)\).
    Associate constructed label \(0\) with \(\widehat{x}_t\)
    and constructed label \(1\) with \(x_t\).

    \item \textbf{Update the weights.}
    Apply the agnostic or realizable weight update defined
    below, using the scores from step 2.

    \item \textbf{Perform scheduled corrections.}
    Each expert \(i=(S,\sigma)\) with \(t\in S\) updates its
    internal copy on the point selected by \(\sigma(t)\),
    labeled with the opposite of its internal prediction,
    as described above. All other copies remain unchanged.
\end{enumerate}

Note that the score \(p_t\) takes finitely many values because the expert
pool is finite and each expert is binary. Hence its maximum over
the nonempty fresh set exists. Finding a maximizing or sufficiently
high-scoring point remains the role of the selection rule in Assumption~\ref{ass:approx-max}.

\paragraph{Agnostic weight update.}
We evaluate each expert against the constructed label \(0\)
on the generated point and \(1\) on the demonstration.
Its average loss on these two labeled examples is
$$
    \ell_t^i
    =\frac{e_t^i(\widehat{x}_t)+1-e_t^i(x_t)}{2}.
$$ 
We use exponential weights to favor experts with smaller cumulative
loss:
$$
    \eta_T=\sqrt{\frac{8\log K_T}{T}},
    \qquad
    w_{t+1}^i=w_t^i\exp(-\eta_T\ell_t^i).
$$
For each comparator \(h\), the proof identifies an expert whose
predictions differ from those of \(h\) on only a few points.
The exponential-weights guarantee then bounds the aggregate's
cumulative loss relative to \(h\).

\paragraph{Realizable weight update.}
We again evaluate each expert against the constructed label \(0\)
on the generated point and \(1\) on the demonstration.
Using the same average loss \(\ell_t^i\), update the weights by
$$
    w_{t+1}^i
    =w_t^i\left(\frac32-\ell_t^i\right)
    =w_t^i\left(
        1+\frac12\bigl(e_t^i(x_t)-e_t^i(\widehat{x}_t)\bigr)
      \right).
$$
This update increases the weights of experts with loss below
\(1/2\) and decreases those with loss above \(1/2\).

\paragraph{Running without a known horizon.}
To obtain anytime generators, we can restart the construction over
successive epochs of lengths
$$
    L_j=2^j \quad (j\ge0)
$$
for agnostic generation, and
$$
    L_0=d,\qquad L_j=d\,2^{2^{j-1}} \quad (j\ge1)
$$
for realizable generation. Each epoch uses its length as the
horizon parameter and starts with fresh predictor copies and
weights.

\section{Experiments}
\label{sec:experiments}

We evaluate the reduction from Section~\ref{sec:agnostic-reduction} on
two tasks: neural architecture and fluorescent protein design.
We ask whether an online predictor can generate designs in a target
performance range after observing only positive demonstrations.
We apply the same reduction to four cold-start predictors: pairwise
logistic regression, naive Bayes, a kernel perceptron, and a neural
network. We compare them with a cold-start autoregressive generator and
a pretrained generator adapted to each task.

\subsection{Converting predictors to generators}
\label{sec:exp-conversion}

\paragraph{Datasets.}
For neural architecture design, we use NAS-Bench-201~\citep{dong2020nasbench201},
a benchmark of 15,625 architectures. Each architecture specifies a
computational cell by assigning one of five operations to each of six
edges. We measure performance by validation accuracy on
CIFAR-100~\citep{krizhevsky2009learning}, an image classification dataset
containing 60,000 color images across 100 classes. Validation accuracy is
the fraction of validation images that the trained network classifies
correctly.

For protein design, we use the fluorescent protein library of
\citet{poelwijk2019epistasis}. Each variant carries one
of two parental amino acids at each of 13 sites. We use the 8,188
variants with usable measurements and measure each variant's performance
by its mean brightness across two experimental measurements.

\paragraph{Tasks and data splits.}
The goal is to generate designs whose performance falls within a target
range. For each dataset, we rank all designs from highest to lowest
performance and divide the ranking into four quartiles before splitting
the data. Each quartile defines a separate task. A generated design
counts as a hit if it falls in that task's target quartile.

For NAS-Bench-201, For NAS-Bench-201, we exclude a fixed set of 1,000 architectures used in
preliminary experiments and randomly split the remaining architectures
into 12,125 training and 2,500 test designs. For proteins, each random split contains 7,164
training and 1,024 test designs. We use 20 splits for architectures
and 10 for proteins.

\begin{algorithm}[t]
\caption{Two-copy reduction with approximate-max proposals}
\label{alg:experimental-reduction}
\begin{algorithmic}[1]
\Require Online predictor \(\mathcal A\), training pool \(P\), and
         positive demonstrations \(d_1,\ldots,d_T\) revealed sequentially
\State Initialize two copies \(\mathcal A_1,\mathcal A_2\) of
       \(\mathcal A\), with score functions \(p_1,p_2\).
\State \(C \gets P\)
\For{\(t=1,\ldots,T\)}
    \State \(s(x) \gets \bigl(p_1(x)+p_2(x)\bigr)/2\)
           for each \(x\in C\)
    \State Output a random \(g_t \in \{x\in C : s(x)\ge \max_{x\in C} s(x)-4/\sqrt{t}\}\).
    \State Observe the next positive demonstration \(d_t\).
    \State \(L_1 \gets p_1(g_t)+1-p_2(d_t)\)
    \State \(L_2 \gets p_2(g_t)+1-p_1(d_t)\)
    \If{\(L_1\ge L_2\)}
        \State Update \(\mathcal A_1\) on \((g_t,0)\) and
               \(\mathcal A_2\) on \((d_t,1)\).
    \Else
        \State Update \(\mathcal A_2\) on \((g_t,0)\) and
               \(\mathcal A_1\) on \((d_t,1)\).
    \EndIf
    \State \(C \gets C\setminus\{g_t,d_t\}\)
\EndFor
\end{algorithmic}
\end{algorithm}

\paragraph{Training and evaluation.}
For each split and each target quartile, we sample 1,000 training designs
from that quartile without replacement. All methods receive this
task-specific sequence of positive demonstrations in the same order,
one at a time.

At round \(t\), the two-copy reduction in
Algorithm~\ref{alg:experimental-reduction} scores each eligible training
design by the mean of its two predictor scores. It proposes a design
drawn uniformly from those within \(4/\sqrt{t}\) of the maximum score.
After observing the next demonstration, the reduction updates one copy
on the proposal with constructed label~0 and the other on the
demonstration with label~1. The generator receives no feedback on
whether its proposal belongs to the target quartile. Past proposals
and revealed demonstrations are ineligible for future proposals.

\begin{figure}[htbp]
    \centering
    \includegraphics[width=\linewidth]{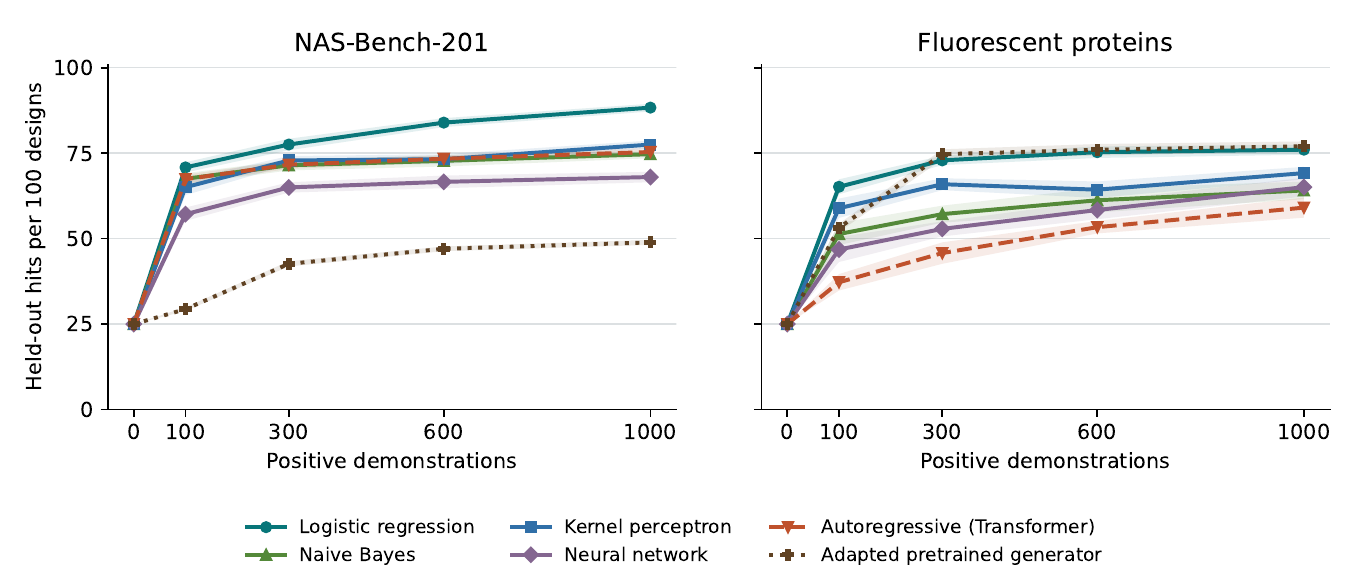}
    \caption{Mean held-out hits per 100 designs versus the number of positive
    demonstrations for NAS-Bench-201 (left) and fluorescent proteins (right).
    Solid lines show converted predictors, dashed lines show the cold-start
autoregressive Transformer, and dotted lines show adapted MetaD2A (left)
and ProGen2-small (right).}
    \label{fig:positive-only-results}
\end{figure}

After 0, 100, 300, 600, and 1,000 demonstrations, we freeze each method
and generate 100 distinct test designs. The reduced generator selects
the designs with the highest mean predictor scores, and each generator
baseline selects the designs with the highest scores under its own model.
Figure~\ref{fig:positive-only-results} reports the number of hits among
these 100 outputs, averaged first over the four target quartiles within
each split and then over splits.

\paragraph{Predictors and generator baselines.}
We apply the reduction to four cold-start predictors: logistic regression
with linear terms and pairwise interaction terms, categorical naive Bayes, a kernel
perceptron based on Hamming distance, and a neural network with one hidden
layer of eight units and a learning rate of 0.1. We compare the resulting
generators with two baselines on each task. The first is a small cold-start autoregressive Transformer trained only
on the positive demonstrations. It contains one Transformer layer with
16-dimensional embeddings and generates a design one choice at a time,
predicting each edge operation or amino acid from the preceding choices. The second is a pretrained
generator adapted to the same positive demonstrations. For architectures,
we use MetaD2A~\citep{lee2021metad2a}, condition its decoder on CIFAR-100
image features, and fine-tune its operation output layer. For proteins,
we use ProGen2-small~\citep{nijkamp2023progen2}, restrict each variable
site to its two parental amino acids, and fit an additive correction to
the pretrained model's log odds.

\paragraph{Results} At 1,000 demonstrations, the four converted predictors averaged 77.2
hits per 100 designs on NAS-Bench-201 and 68.6 on fluorescent proteins,
averaging equally over predictors and target quartiles. These means were comparable to the cold-start autoregressive Transformer:
the converted predictors obtained 77.2 versus 75.4 hits on NAS-Bench-201
and 68.6 versus 59.1 hits on proteins. They were also within 10 hits of
adapted ProGen2-small on proteins, which obtained 77.0 hits. Logistic
regression performed best among the converted predictors on both tasks,
with 88.3 hits on architectures and 76.0 on proteins. Adapted MetaD2A
achieved 89.6 hits on the highest-performing architecture quartile but
only 48.9 across all four. One plausible explanation is that MetaD2A was
pretrained to generate high-performing architectures, whereas our evaluation
gives equal weight to high-, intermediate-, and low-performing designs.

\subsection{Ablation Study}
\label{sec:positive-predictor-control}

Our reduction has two main components: it treats its own proposals as
artificial negative examples, and it uses two predictor copies. We
separate their effects using three controls. \emph{Positive only}
updates a single predictor only on the positive demonstrations.
\emph{One copy, two updates} first updates one predictor on the proposal
with label \(0\), and then on the demonstration with label \(1\).
\emph{Two-copy reduction} assigns these two updates to separate
predictor copies according to our reduction. Finally,
\emph{Supervised} uses one copy but queries the true label of each
proposal, providing a reference for what could be achieved if output
feedback were available. All methods receive the same positive
demonstrations, and all methods that produce training proposals use the
near-maximum selection rule.

\begin{figure}[htbp]
    \centering
    \includegraphics[width=.91\linewidth]
    {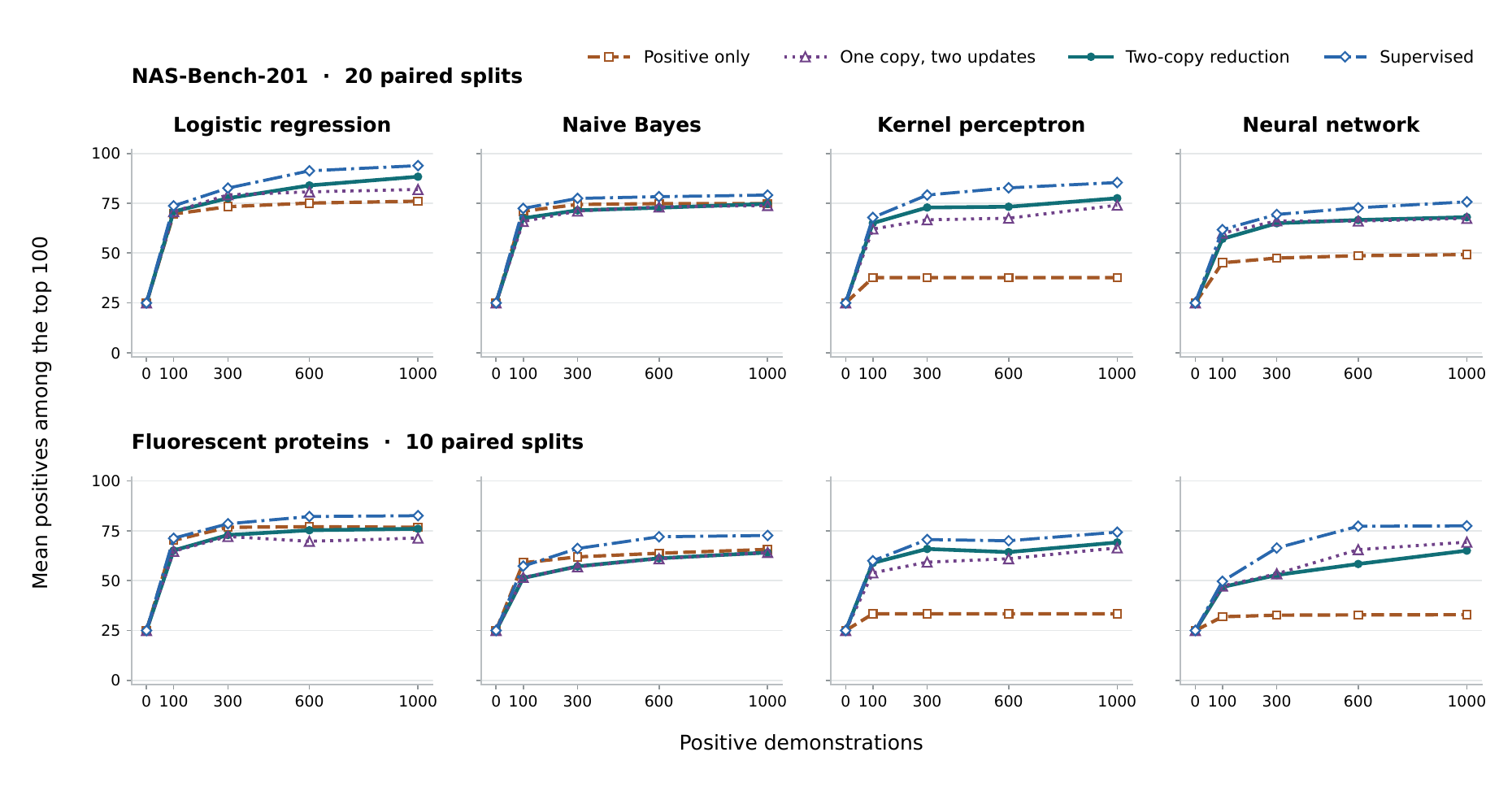}
    \caption{
    Mean number of positives among the 100 highest-ranked held-out
    designs as positive demonstrations accumulate. Results are averaged
    across the four target windows within each split, and each column
    corresponds to one predictor family. Supervised queries the true
    label of each proposal; the other methods receive no output
    feedback.
    }
    \label{fig:direct-positive-control}
\end{figure}

Figure~\ref{fig:direct-positive-control} shows that the artificial
negative update is responsible for most of the improvement. For the
kernel perceptron, moving from positive-only training to one-copy
training increases the final number of hits from 37.7 to 74.0 on NAS
and from 33.4 to 66.5 on proteins. The neural network also benefits
substantially on both tasks. Positive-only training can work well for
some predictors, such as naive Bayes, but it does not provide a
predictor-independent conversion.

The two-copy construction provides a smaller and
predictor-dependent empirical improvement. For example, it increases
the kernel perceptron's final result to 77.5 on NAS and 69.2 on
proteins. For the protein neural network, however, the one-copy method
performs better than the two-copy method. Thus, the main empirical gain
comes from assigning constructed negative labels to the generated
proposals. This supports our original view that the second copy serves primarily
a theoretical purpose. An online predictor processes one labeled example
per round, whereas each round of the reduction produces two labeled
examples: the generated proposal and the positive demonstration. Using
two copies allows one example to be assigned to each copy, aligning the
generation procedure with the predictor's regret guarantee.

As expected, querying the true proposal labels performs best on average.
Relative to the one-copy method that always assigns proposal label \(0\),
it increases the final mean from 74.3 to 83.5 hits on NAS and from 67.8
to 76.8 hits on proteins. This comparison measures the remaining cost of operating without
output feedback; the supervised method lies outside the setting studied
in this paper.

\subsection{Proposal Selection Rules}
\label{sec:proposal-selection}

We compare five rules for selecting the proposal used in the predictor
update. Two rules satisfy the selection condition in
Theorem~\ref{thm:two-copy}. Let \(M_t\) be the highest mean predictor
score among the eligible designs. \emph{Maximum} selects a design with
score \(M_t\), while \emph{near maximum} samples uniformly from designs
with scores at least \(M_t-4/\sqrt{t}\).

For comparison, we also test three rules outside the guarantee of the
theorem: selecting the design whose score is closest to \(0.5\), closest
to the median score in the eligible pool, or smallest. We run every rule
both with the constructed proposal label \(0\) used by our reduction and
with proposal label \(1\). All other settings remain fixed.

\begin{table*}[htbp]
\centering
\small
\setlength{\tabcolsep}{3.5pt}
\resizebox{\textwidth}{!}{%
\begin{tabular}{lrrrrrrrr}
\toprule
& \multicolumn{4}{c}{NAS-Bench-201}
& \multicolumn{4}{c}{Fluorescent proteins} \\
\cmidrule(lr){2-5}
\cmidrule(lr){6-9}
& \multicolumn{2}{c}{Proposal label \(0\)}
& \multicolumn{2}{c}{Proposal label \(1\)}
& \multicolumn{2}{c}{Proposal label \(0\)}
& \multicolumn{2}{c}{Proposal label \(1\)} \\
Selection rule
& Online (\%) & Held-out
& Online (\%) & Held-out
& Online (\%) & Held-out
& Online (\%) & Held-out \\
\midrule
Maximum
& \textbf{56.3} & 52.5
& \textbf{42.4} & 50.0
& \textbf{46.1} & 46.9
& \textbf{39.2} & 48.1 \\

\cellcolor{oursblue}Near maximum
& \cellcolor{oursblue}\textbf{42.9}
& \cellcolor{oursblue}\textbf{77.2}
& 31.3
& 54.6
& \cellcolor{oursblue}\textbf{32.8}
& \cellcolor{oursblue}\textbf{68.6}
& \textbf{29.7}
& \textbf{49.2} \\

Closest to \(0.5\)
& 42.3 & \textbf{77.2}
& 13.3 & \textbf{55.0}
& 27.3 & \textbf{70.3}
& 14.4 & 47.7 \\

Closest to median
& 15.1 & 70.3
& 18.6 & \textbf{54.7}
& 13.8 & 64.9
& 16.0 & \textbf{50.2} \\

Minimum
& 6.2 & 62.9
& 11.5 & 51.8
& 5.9 & 49.9
& 15.2 & 41.7 \\
\bottomrule
\end{tabular}%
}
\caption{
Effect of the training-time proposal rule and constructed proposal
label. Online is the percentage of the 1,000 training proposals that
belong to the target set. Held-out is the number of positives among the
final 100 test outputs. Results are averaged equally over four
predictors and four target windows. The best and second-best results
within each column are bold. The near-maximum rule with proposal label
\(0\), used in our main experiments, is highlighted.
}
\label{tab:quartile-selection}
\end{table*}

With proposal label \(0\), exact maximization produces the most positive
proposals online but performs poorly after training. The maximizer is
both a generated output and a point assigned constructed label \(0\).
Repeatedly assigning label \(0\) to the highest-scoring design can
therefore suppress precisely the region that the predictor currently
considers most promising. Near maximum avoids repeatedly updating on the
exact maximizer while remaining close enough to preserve the theoretical
guarantee. It sacrifices some online performance but produces a
substantially better frozen generator.

We also find that selecting a score close to \(0.5\) can perform as well
as, or sometimes better than, near maximum in these experiments.
However, this rule is not covered by our theorem, and its benefit varies
considerably across predictors. Understanding when such alternative
selection rules improve generation is an interesting open problem. 

Changing the proposal label from \(0\) to \(1\) generally reduces
held-out performance. It hurts under every selection rule on NAS and
under four of the five rules on proteins. The effect also varies across predictors, with
some predictors benefiting from label \(1\) under maximum selection.
We provide the full per-predictor results in Appendix~\ref{app:proposal-label}.

\section{Case Study: Species-Location Generation}
\label{sec:application}

We believe that prediction-to-generation reductions can be useful for inverse design, where the goal is to construct inputs with desired properties, such as functional biological sequences or optical structures with prescribed responses. In these settings, predictive models can guide design when evaluating new candidates is costly and finding suitable inputs remains challenging. In fact, several existing methods already illustrate this principle: the neural-adjoint method searches for designs by differentiating through a learned forward predictor~\citep{ren2020neuraladjoint}; Fast SeqProp optimizes DNA and protein sequences using differentiable predictors~\citep{linder2021fast}; and DIDgen generates molecules by optimizing the inputs of a fixed graph neural network property predictor~\citep{therrien2025gnn}. These methods demonstrate the practical value of using predictors to construct desired examples. We further explore this approach in a case study on species-location generation.

We consider generating geographic locations at which a specified plant species may occur. We use presence records from GeoPlant~\citep{picek2024geoplant} across 20 species, represented by their anonymized dataset IDs (listed in Appendix~\ref{app:application-details}).

We partition the geographic region into cells and assign 50\% of the cells to pretraining, 25\% to online demonstrations, and 25\% to evaluation. All observations in the same cell remain in the same partition. We pretrain a SINR spatial predictor~\citep{cole2023sinr}, freeze its feature extractor, and then reveal 500 positive demonstrations sequentially. We compare a frozen predictor, a predictor updated only on the positive demonstrations, and our two-copy reduction. Our reduction assigns constructed label \(0\) to each generated proposal and label \(1\) to the observed demonstration.

We are not aware of an established generator designed specifically for this presence-only species-location task. We therefore implement four general-purpose density models: Real NVP~\citep{dinh2017realnvp}, Masked Autoregressive Flow (MAF)~\citep{papamakarios2017maf}, a denoising diffusion model~\citep{ho2020ddpm}, and kernel density estimation (KDE)~\citep{silverman1986density}. Like the SINR predictor, these generators are first trained from scratch on the positive observations in the pretraining partition. They then receive the same 500 positive demonstrations used by our reduction. Thus, all methods use the same pretraining partition and online demonstration budget.

At evaluation, each method generates ten locations in the held-out region, with every pair of generated locations separated by at least 25\,km. We report the mean geodesic distance from each generated location to its nearest hidden observation, averaged over three random splits.

\begin{table*}[t]
\centering
\small
\setlength{\tabcolsep}{5pt}
\resizebox{\textwidth}{!}{%
\begin{tabular}{lrrrrrrr}
\toprule
Metric
& Frozen
& Positive-only
& \cellcolor{oursblue}\textbf{Ours}
& RealNVP
& MAF
& Diffusion
& KDE \\
\midrule

Mean distance (km) 
& \(23.67 \pm 3.09\)
& \(36.81 \pm 5.13\)
& \cellcolor{oursblue}\(\mathbf{18.96} \pm 1.20\)
& \(\mathbf{20.57} \pm 0.92\)
& \(22.36 \pm 0.82\)
& \(28.33 \pm 1.13\)
& \(20.99 \pm 1.22\) \\

Maximum distance (km) 
& 55.24
& 90.08
& \cellcolor{oursblue}\textbf{31.20}
& \textbf{28.75}
& 31.47
& 40.40
& 35.12 \\

Top-2 species (/20)
& \textbf{9}
& 1
& \cellcolor{oursblue}\textbf{10}
& 6
& 5
& 1
& 8 \\

\bottomrule
\end{tabular}%
}
\caption{
Species-location generation across 20 species.
Each method generates ten locations with at least 25\,km pairwise
separation. For each species, we average the distance from generated
locations to their nearest held-out occurrence records over three
data splits.
Mean distance reports the equally weighted average across species,
with its standard error across the 20 species.
Maximum distance is the largest of these 20 species-level averages.
Top-2 counts the species on which a method ranks among the best two,
using unrounded species-level averages.
The best and second-best methods in each row are bold;
our two-copy reduction is highlighted.
Complete per-species results appear in
Table~\ref{tab:geoplant-all-species}.
}
\label{tab:geoplant-summary}
\end{table*}

In Table~\ref{tab:geoplant-summary}, our two-copy reduction achieves the lowest mean geodesic distance across the 20 species (\(18.96 \pm 1.20\,\mathrm{km}\)) and ranks in the top two on half of them (\(10/20\)). It also more than halves the cross-species standard error compared with the frozen predictor (\(3.09\,\mathrm{km}\)) and positive-only adaptation (\(5.13\,\mathrm{km}\)), avoiding their worst-case errors (\(55.24\) and \(90.08\,\mathrm{km}\)).

\begin{figure*}[t]
    \centering
    \includegraphics[width=0.88\textwidth]{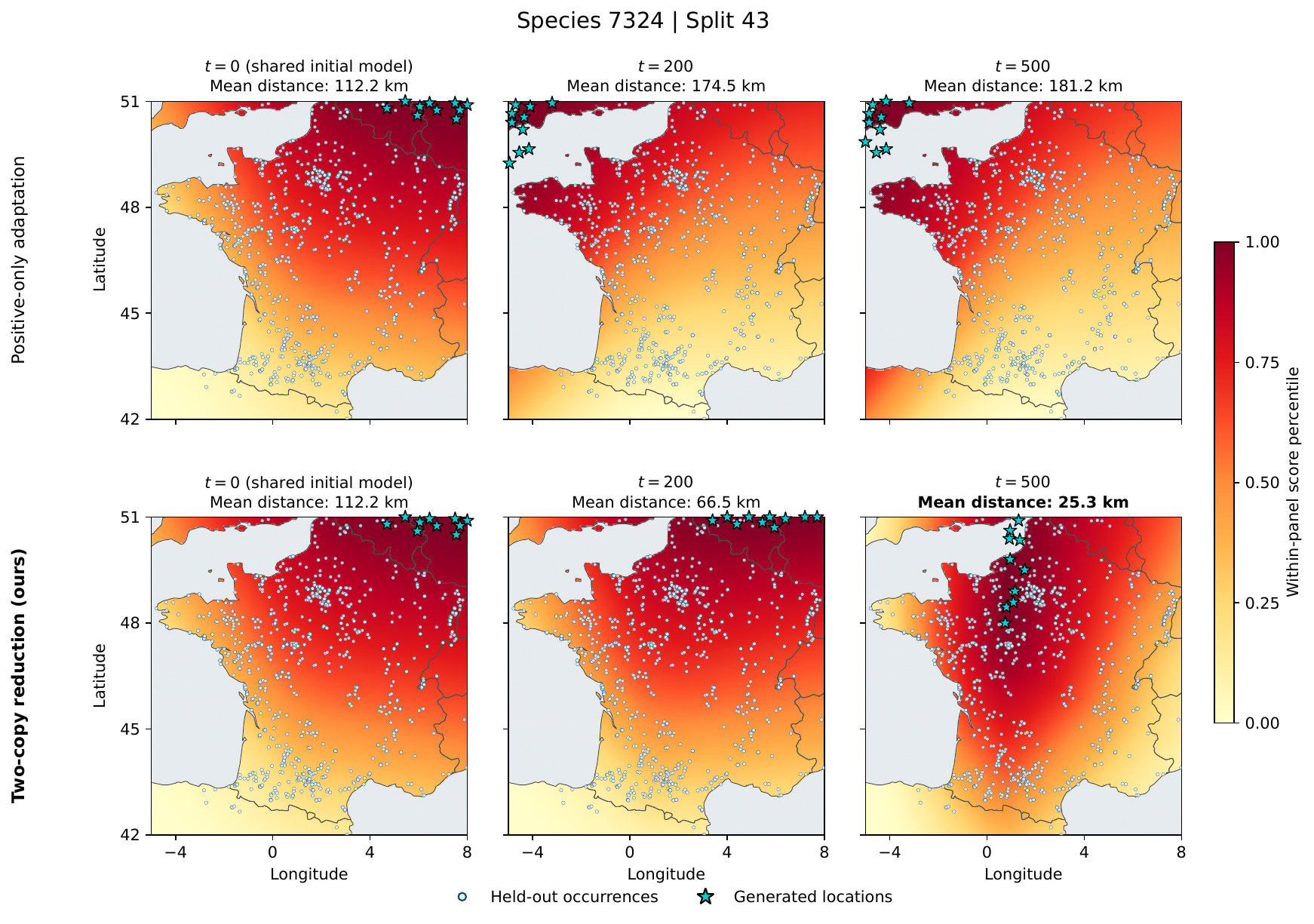}
    \caption{
    Spatial evolution for species 7324 on split 43.
    Rows compare positive-only adaptation and our two-copy reduction after \(0\), \(200\), and \(500\) positive demonstrations. Both start from the same pretrained predictor. The initial predictor generates locations far from held-out occurrences; positive-only adaptation further increases the mean distance from \(112.2\) to \(181.2\)\,km, whereas our reduction decreases it to \(25.3\)\,km. Background colors show within-panel score percentiles over the full plotting domain, rather than calibrated occurrence probabilities. Circles mark held-out occurrences; stars mark ten generated locations with at least \(25\)\,km pairwise separation. Ocean masking is for visualization only and does not restrict generation. This split was selected for diagnostic illustration.
    }
    \label{fig:species_7324}
\end{figure*}

The spatial trajectories show two failure modes of positive-only adaptation. First, when the pretrained predictor starts with strong regional bias, positive-only updates fail to remove it: on species~7324, the three-split mean drops from \(46.82\,\mathrm{km}\) (frozen) to \(18.91\,\mathrm{km}\) with our reduction, but rises to \(90.08\,\mathrm{km}\) with positive-only updates (Figure~\ref{fig:species_7324} shows a single representative split, split~43). Second, positive-only updates can break calibration on an initially accurate predictor: on species~4498, the three-split mean degrades from \(11.43\,\mathrm{km}\) to \(65.60\,\mathrm{km}\), while our reduction keeps it at \(14.24\,\mathrm{km}\) (split~41 in Figure~\ref{fig:species_4498}, Appendix~\ref{app:application-details}).

Both failure modes stem from the same mechanism: without negative feedback, positive demonstrations alone do not penalize high-scoring regions that the model already favors. Assigning constructed label \(0\) to self-generated proposals suppresses these unverified modes while demonstrations continue to reinforce supported regions, all without requiring ground-truth validity feedback. 

We also compare against an offline SINR model retrained end-to-end on all presence records from the 75\% non-evaluation cells (Appendix~\ref{app:application-details}). Although full retraining lowers the mean distance (\(16.72\) vs.\ \(18.96\,\mathrm{km}\)), our reduction updates only the prediction heads online and yields a lower worst-case species error (\(31.20\) vs.\ \(42.81\,\mathrm{km}\)).

\section{Discussion and Future Directions}
\label{sec:discussion}

Our results suggest several directions for further study.

\paragraph{Alternative predictor-to-generator reductions.}
Our reductions establish that online prediction can be converted into
generation, but they are unlikely to be the only possible constructions.
An important theoretical question is whether other reductions can provide
better regret bounds, require fewer predictor copies, or use weaker
assumptions on the predictor and the example space. The proposal-selection
rule is particularly important. Our theory permits any sufficiently
near-maximal proposal, while our experiments show that different choices
within this set can lead to substantially different empirical behavior.
It would be useful to characterize how the proposal should be selected. Another
direction is to study prediction-to-generation reductions beyond the
adversarial online setting. For example, i.i.d.\ demonstrations or
distributional assumptions on the examples may permit simpler algorithms,
stronger rates, or guarantees for computationally efficient approximate
maximization.

\paragraph{Learning from self-generated examples.}
A central feature of our reduction is that it continues learning from its
own proposals without observing their true labels. Related ideas appear
in self-training, where model predictions are used as pseudo-labels for
unlabeled data~\citep{xie2020selftraining}, and in self-play fine-tuning,
where model-generated responses are contrasted with human
demonstrations~\citep{chen2024spin}. Our setting raises a more general
question: how should a learner use an example that it selected itself
when the example's true label is unavailable? Our theory assigns
constructed label \(0\) to every proposal, but our experiments indicate
that the best choice may depend on the predictor, the proposal-selection
rule, and the current state of learning. It remains open when a
self-generated example should receive label \(0\) or label \(1\), which
proposal should be used for the update, and whether the example used for
learning should also be the generator's output. These decisions could
potentially be made adaptively using the predictor's scores, uncertainty,
or update history.

\paragraph{Applications of prediction-to-generation.}
Predictive models have already been used to guide generation in several
ways. Examples include adaptive sampling with a property
predictor~\citep{brookes2019conditioning}, classifier-guided image
generation~\citep{dhariwal2021diffusion}, and discriminator-guided text
generation~\citep{yang2021fudge}. These methods generally combine a
predictor with an existing generative model or a domain-specific sampling
procedure. Predictor-to-generator reductions offer a complementary
possibility: using an existing predictor itself as the starting point for
generation. This may be especially useful when strong predictors already
exist, negative examples or output feedback are difficult to obtain, and
a specialized generator is unavailable or expensive to train. Beyond
serving as a standalone generator, the reduced predictor could also guide
an existing generative model by reranking candidates, steering its
sampling procedure, or providing an adaptive search objective.
Characterizing the domains and predictor properties for which these
approaches are most effective is an important direction for future work.

\bibliographystyle{plainnat}
\bibliography{reference}

\appendix
\section{Proof of Section~\ref{sec:realizable-reduction}}

\label{app:weak-proof}

We first show that the weak prediction guarantee bounds the
number of corrections, and then identify a matching expert
for each comparator. We analyze the fixed-horizon construction
for every prefix of its run and finally apply these bounds
to the anytime generators.

\begin{lemma}[Weak prediction implies bounded mistakes]
\label{lem:conservative-simulation}
Suppose \(M_C^{\mathrm{pred}}(\Acal)<C\).
Construct a predictor \(\Bcal\) that maintains an initially
empty copy of \(\Acal\). On each round, \(\Bcal\) predicts
using this copy. After observing the true label, it updates
the copy on the current labeled example only if its prediction
was incorrect; otherwise, it leaves the copy's state and
internal round counter unchanged.
Then \(\Bcal\) makes at most \(C-1\) mistakes on every
realizable sequence.
\end{lemma}

\begin{proof}
Suppose \(\Bcal\) makes at least \(C\) mistakes on a sequence
realized by \(h^\star\). Let \(z_1,\ldots,z_C\) be the points
at its first \(C\) mistakes, in chronological order.

Run a fresh copy of \(\Acal\) on the labeled sequence
$$
    (z_1,h^\star(z_1)),\ldots,(z_C,h^\star(z_C)).
$$
We show that this copy makes all \(C\) predictions incorrectly.

At \(z_1\), both the fresh copy and the copy maintained by
\(\Bcal\) are in their initial state: \(\Bcal\) has not yet
made a mistake and therefore has not updated its copy.
They make the same incorrect prediction and then both update
on \((z_1,h^\star(z_1))\).

More generally, suppose the two copies have the same state
after updating on \((z_k,h^\star(z_k))\). Before reaching
\(z_{k+1}\), \(\Bcal\) makes no further mistakes, so it leaves
its copy unchanged. The two copies therefore make the same
incorrect prediction at \(z_{k+1}\) and receive the same update.
By induction, the fresh copy errs on all \(C\) points.

This is a realizable sequence of length \(C\), contradicting
\(M_C^{\mathrm{pred}}(\Acal)<C\). Hence \(\Bcal\) makes at most
\(C-1\) mistakes.
\end{proof}

This lemma shows that any weak predictor can be converted into
a predictor with a bounded-mistake guarantee. At the level of
hypothesis classes, it implies that any class admitting a weak
predictor is online learnable in the realizable setting.

For the remainder of the proof, assume \(d=C-1\ge1\).
We handle \(C=1\) separately at the end.

\begin{lemma}[Matching expert]
\label{lem:weak-matching-expert}
Fix a run of the construction with horizon parameter \(T\).
For every \(h\in\Hcal\) and every \(t\le T\), there is an
expert \(i_h\in\mathcal I_{T,d}\) such that
$$
    \sum_{s=1}^{t}\left(
        \mathbf 1\{e_s^{i_h}(\widehat{x}_s)\ne h(\widehat{x}_s)\}
        +\mathbf 1\{e_s^{i_h}(x_s)\ne h(x_s)\}
    \right)\le\min\{d,t\}.
$$
\end{lemma}

\begin{proof}
Fix \(h\in\Hcal\), \(t\le T\), and the actual generated points
and demonstrations from the first \(t\) rounds.
Consider an auxiliary copy of \(\Acal\), initially empty,
with access to the labels supplied by \(h\).
On each round \(s=1,\ldots,t\), evaluate its predictions
at both points before making any update:
\begin{itemize}
    \item If its prediction at \(\widehat{x}_s\) is incorrect,
    update on \((\widehat{x}_s,h(\widehat{x}_s))\).
    \item Otherwise, if its prediction at \(x_s\) is incorrect,
    update on \((x_s,h(x_s))\).
    \item If both predictions are correct, leave the copy unchanged.
\end{itemize}
Every update is on an incorrectly predicted example labeled
by \(h\). As in Lemma~\ref{lem:conservative-simulation},
\(C\) such updates would give a realizable sequence of length
\(C\) on which \(\Acal\) makes \(C\) mistakes. Hence the
auxiliary copy makes at most \(d=C-1\) updates, and at most
\(t\) because it updates at most once per round.

Our expert pool contains every correction schedule with at
most \(d\) updates, so it contains one that reproduces the
auxiliary copy's updates. Specifically, let
\(S\subseteq\{1,\ldots,t\}\) record its update rounds, and let
\(\sigma(s)\) record whether it uses the generated point or
the demonstration. Schedule no corrections after round \(t\).
Since \(|S|\le\min\{d,t\}\), the corresponding expert
\(i_h=(S,\sigma)\) belongs to \(\mathcal I_{T,d}\).
We next show that this expert's internal predictor has the
same state as the auxiliary copy throughout the first \(t\)
rounds.

The auxiliary copy and expert \(i_h\)'s internal copy have
identical states throughout the first \(t\) rounds.
Indeed, they start in the same state and remain unchanged
on unscheduled rounds. On a scheduled round \(s\), let \(u\) be the point on which
the auxiliary copy updates. By the definition of \(\sigma(s)\),
the expert also updates on \(u\). Since their states agree,
their internal predictions at \(u\) are identical. The auxiliary
copy's prediction is incorrect, so
$$
    h(u)=1-a_s^{i_h}(u).
$$
Both copies therefore receive the same labeled example and
remain in the same state.

On an unscheduled round, both internal predictions agree
with \(h\), and the expert uses them unchanged.
On a scheduled round, at least one internal prediction is
incorrect, and the expert complements both predictions.
If the internal copy is wrong at both points, complementing
its predictions makes the expert agree with \(h\) at both.
If the internal copy is wrong at only one point, complementing
its predictions corrects that point but introduces an error
at the other. Thus the expert disagrees with \(h\) on at most
one point per scheduled round and on neither point otherwise.
Its total number of disagreements is therefore at most
\(|S|\le\min\{d,t\}\).

\end{proof}
\begin{lemma}[Size of the expert pool]
\label{lem:expert-count}
For integers \(T,d\ge1\), let
$$
    K_T=\sum_{j=0}^{\min\{d,T\}}\binom{T}{j}2^j.
$$
Then
$$
    \log K_T
    =O\left(d\log\left(1+\frac Td\right)\right),
    \qquad
    \min\{d,T\}
    \le\sqrt{\frac{T\log K_T}{\log3}},
$$
where the implicit constant is universal.
\end{lemma}

\begin{proof}
If \(T<d\), then \(K_T=3^T\). Since
\(\log(1+u)\ge u/2\) for \(0\le u\le1\),
$$
    \log K_T=T\log3
    \le2\log3\,d\log\left(1+\frac Td\right).
$$
If \(T\ge d\), encode each schedule as a subset of the
\(2T\) possible round--point pairs. With \(z=d/(2T)\),
$$
    K_T
    \le\sum_{j=0}^d\binom{2T}{j}
    \le z^{-d}(1+z)^{2T}
    \le\left(\frac{2eT}{d}\right)^d.
$$
Here the second inequality follows from \(z^j\ge z^d\)
for \(j\le d\). Taking logarithms proves the first bound.

For the second bound, put \(r=\min\{d,T\}\).
On any fixed \(r\) rounds, each round can be unscheduled
or use either correction choice. Hence \(K_T\ge3^r\), so
$$
    r^2\le Tr\le\frac{T\log K_T}{\log3}.
$$
Taking square roots completes the proof.
\end{proof}

\paragraph{Agnostic generation.}

Fix a horizon parameter \(T\), a prefix of \(t\le T\) rounds,
and a comparator \(h\in\Hcal\). Write
\(E_t=\sum_{s=1}^t\varepsilon_s\).
For any score function \(f:\Xcal\to[0,1]\), define
$$
    \ell_s(f)=\frac{f(\widehat{x}_s)+1-f(x_s)}{2}.
$$
This is the average loss of \(f\) when the generated point
\(\widehat{x}_s\) is labeled \(0\) and the demonstration
\(x_s\) is labeled \(1\).

Let \(w_s^i\) be expert \(i\)'s weight before round \(s\).
Denote the total weight, normalized weights, and aggregate score to be
$$
    W_s=\sum_{i\in\mathcal I_{T,d}}w_s^i,
    \qquad
    q_s^i=\frac{w_s^i}{W_s},
    \qquad
    p_s(x)=\sum_{i\in\mathcal I_{T,d}}q_s^i e_s^i(x).
$$
All sums over experts below range over \(\mathcal I_{T,d}\).
Since \(\sum_i q_s^i=1\), the aggregate's loss satisfies
$$
\begin{aligned}
    \ell_s(p_s)
    &=\frac{p_s(\widehat{x}_s)+1-p_s(x_s)}{2}\\
    &=\sum_i q_s^i
      \frac{e_s^i(\widehat{x}_s)+1-e_s^i(x_s)}{2}\\
    &=\sum_i q_s^i\ell_s(e_s^i).
\end{aligned}
$$
We first show that the aggregate's cumulative loss cannot
exceed that of any expert by too much. The intuition is that
the weight update gives greater relative weight to experts
with smaller cumulative loss, allowing the aggregate to
perform nearly as well as any individual expert. Recall that \(w_1^i=1/K_T\) and
$$
    w_{s+1}^i=w_s^i\exp\bigl(-\eta_T\ell_s(e_s^i)\bigr),
    \qquad
    \eta_T=\sqrt{\frac{8\log K_T}{T}}.
$$
Since \(\ell_s(e_s^i)\in[0,1]\), Hoeffding's lemma gives
$$
\begin{aligned}
    \log\frac{W_{s+1}}{W_s}
    &=\log\left(
        \sum_i q_s^i\exp\bigl(-\eta_T\ell_s(e_s^i)\bigr)
      \right)\\
    &\le-\eta_T\sum_i q_s^i\ell_s(e_s^i)
         +\frac{\eta_T^2}{8}\\
    &=-\eta_T\ell_s(p_s)+\frac{\eta_T^2}{8}.
\end{aligned}
$$
Using \(W_1=1\) and summing over the first \(t\) rounds,
$$
    \log W_{t+1}
    \le-\eta_T\sum_{s=1}^t\ell_s(p_s)
       +\frac{t\eta_T^2}{8}.
$$
On the other hand, for every expert \(i\),
$$
    W_{t+1}\ge w_{t+1}^i
    =\frac1{K_T}
      \exp\left(-\eta_T\sum_{s=1}^t\ell_s(e_s^i)\right).
$$
Combining the upper and lower bounds yields
$$
\begin{aligned}
    \sum_{s=1}^t
    \bigl(\ell_s(p_s)-\ell_s(e_s^i)\bigr)
    &\le\frac{\log K_T}{\eta_T}+\frac{\eta_Tt}{8}\\
    &\le\frac{\log K_T}{\eta_T}+\frac{\eta_TT}{8}\\
    &=\sqrt{\frac{T\log K_T}{2}}.
\end{aligned}
$$
Now, choose the expert \(i_h\) supplied by
Lemma~\ref{lem:weak-matching-expert} for the first \(t\) rounds.
On each round,
$$
\begin{aligned}
    \ell_s(e_s^{i_h})-\ell_s(h)
    &=\frac12\left(
        e_s^{i_h}(\widehat{x}_s)-h(\widehat{x}_s)
        -e_s^{i_h}(x_s)+h(x_s)
      \right)\\
    &\le\frac12\left(
        \mathbf 1\{e_s^{i_h}(\widehat{x}_s)\ne h(\widehat{x}_s)\}
        +\mathbf 1\{e_s^{i_h}(x_s)\ne h(x_s)\}
      \right).
\end{aligned}
$$
The lemma therefore gives
$$
    \sum_{s=1}^t
    \bigl(\ell_s(e_s^{i_h})-\ell_s(h)\bigr)
    \le\frac{\min\{d,t\}}2.
$$
Adding the two comparisons, we obtain
$$
    \sum_{s=1}^t
    \bigl(\ell_s(p_s)-\ell_s(h)\bigr)
    \le\sqrt{\frac{T\log K_T}{2}}
       +\frac{\min\{d,t\}}2.
$$

We then convert our constructed loss bound into the generation regret.
The selection rule and freshness of \(x_s\) imply
\(p_s(\widehat{x}_s)\ge p_s(x_s)-\varepsilon_s\).
Hence
$$
    \ell_s(p_s)
    =\frac{1+p_s(\widehat{x}_s)-p_s(x_s)}2
    \ge\frac{1-\varepsilon_s}{2}.
$$
Since
$$
    2\ell_s(h)=1-\bigl(h(x_s)-h(\widehat{x}_s)\bigr),
$$
it follows that
$$
    h(x_s)-h(\widehat{x}_s)
    \le2\bigl(\ell_s(p_s)-\ell_s(h)\bigr)+\varepsilon_s.
$$
Summing and applying the loss bound gives
$$
\begin{aligned}
    \sum_{s=1}^t
    \bigl(h(x_s)-h(\widehat{x}_s)\bigr)
    &\le2\sum_{s=1}^t
         \bigl(\ell_s(p_s)-\ell_s(h)\bigr)+E_t\\
    &\le\sqrt{2T\log K_T}+\min\{d,t\}+E_t,
\end{aligned}
$$

By Lemma~\ref{lem:expert-count}, the preceding bound is
\(O(\sqrt{T\log K_T})+E_t\).
Finally, to obtain a guarantee without knowing the horizon,
restart the algorithm over epochs of planned lengths
\(L_j=2^j\), using \(L_j\) as the horizon parameter in epoch
\(j\). Applying the preceding bound, the regret on any
observed prefix of that epoch is at most
$$
    O\bigl(\sqrt{L_j\log K_{L_j}}\bigr)
    +\sum_{\text{rounds in the prefix}}\varepsilon_s.
$$

Now let \(T\) denote the total evaluation horizon and \(J\)
the last epoch begun by time \(T\).
Since epoch \(j\) starts at global round \(2^j\), we have
\(L_J=2^J\le T\). By Lemma~\ref{lem:expert-count},
$$
    \log K_{L_j}=O\bigl(d\log(T+1)\bigr)
    \qquad (j\le J).
$$
Also,
$$
    \sum_{j=0}^J\sqrt{L_j}
    =\sum_{j=0}^J2^{j/2}
    =O(\sqrt T).
$$
For any fixed comparator \(h\), sum the prefix bounds over
the completed epochs and the observed part of the final epoch.
Each observed round contributes its selection error exactly
once, so
$$
\begin{aligned}
    \sum_{s=1}^T
    \bigl(h(x_s)-h(\widehat{x}_s)\bigr)
    &\le O\left(\sum_{j=0}^J
        \sqrt{L_j\log K_{L_j}}\right)+E_T\\
    &\le c_{\mathrm a}\sqrt{dT\log(T+1)}+E_T.
\end{aligned}
$$
Taking the suprema over comparators and legal plays proves
the agnostic bound.

\paragraph{Realizable generation.}
The realizable setting uses a similar approach as the agnostic setting.  Fix a horizon parameter \(T\) and a prefix of \(t\le T\)
rounds. Let \(h^\star\) realize the demonstrations, so
\(h^\star(x_s)=1\) for every \(s\le t\).
Use the notation \(W_s\), \(p_s\), and \(\ell_s\) from the
agnostic analysis, and write
\(E_t=\sum_{s=1}^t\varepsilon_s\).

We first bound the total weight. Under the realizable update
\(w_{s+1}^i=w_s^i(3/2-\ell_s(e_s^i))\),
$$
\begin{aligned}
    W_{s+1}
    &=W_s\left(\frac32-\ell_s(p_s)\right)\\
    &=W_s\left(
        1+\frac12\bigl(p_s(x_s)-p_s(\widehat{x}_s)\bigr)
      \right)\\
    &\le W_s e^{\varepsilon_s/2}.
\end{aligned}
$$
The last inequality follows from the selection rule in Assumption~\ref{ass:approx-max} and
\(1+z\le e^z\). Since \(W_1=1\), multiplying these bounds gives
$$
    W_{t+1}\le e^{E_t/2}.
$$

Next, we lower-bound the weight of a matching expert. Let
$$
    N_t=\sum_{s=1}^t
    \mathbf 1\{h^\star(\widehat{x}_s)=0\}
$$
be the number of invalid outputs. 
Consider a hypothetical expert whose predictions agree with
\(h^\star\). Since every demonstration satisfies
\(h^\star(x_s)=1\), its weight-update factor would be
$$
    1+\frac12\bigl(h^\star(x_s)-h^\star(\widehat{x}_s)\bigr)
    =
    \begin{cases}
        3/2,&\text{if the output is invalid},\\
        1,&\text{if the output is valid}.
    \end{cases}
$$
Starting from weight \(1/K_T\), its weight would therefore
be multiplied by \(3/2\) exactly \(N_t\) times, giving
\(K_T^{-1}(3/2)^{N_t}\) after \(t\) rounds.

The hypothetical expert need not belong to our pool.
However, Lemma~\ref{lem:weak-matching-expert} provides an
expert \(i_{h^\star}\) whose predictions differ from
\(h^\star\) at most \(d\) times across the two points per round.

Compare its weight with that of the hypothetical expert.
Whenever their predictions agree at both points, their
weight-update factors are identical. Changing one prediction
can decrease the factor from \(1\) to \(1/2\), or from
\(3/2\) to \(1\), so each disagreement costs at most a
factor of two. With at most \(d\) disagreements in total,
the matching expert's weight is therefore at least
\(2^{-d}\) times the hypothetical expert's weight:
$$
    w_{t+1}^{i_{h^\star}}
    \ge \frac1{K_T}\,2^{-d}(3/2)^{N_t}.
$$
Since an individual weight cannot exceed the total weight,
$$
    \frac1{K_T}\,2^{-d}(3/2)^{N_t}
    \le W_{t+1}\le e^{E_t/2}.
$$
Taking logarithms and rearranging gives
$$
    N_t\le
    \frac{\log K_T+d\log2+E_t/2}{\log(3/2)}.
$$
This bound holds for every prefix length \(t\le T\). This proofs the bound for any horizon $T$.

Finally, to obtain a guarantee without knowing the horizon,
restart the algorithm over epochs of planned lengths
$$
    L_0=d,\qquad
    L_j=d\,2^{2^{j-1}}\quad(j\ge1).
$$
Apply the preceding prefix bound within each epoch, using
\(L_j\) as its horizon parameter.

Now let \(T\) denote the total evaluation horizon.
If \(T\le d\), there are at most \(T\) mistakes, and
$$
    T\le2d\log\left(1+\frac Td\right),
$$
which gives the claimed bound in this range.

Suppose \(T>d\), and let \(J\ge1\) be the last epoch begun
by time \(T\). By Lemma~\ref{lem:expert-count},
$$
\begin{aligned}
    \sum_{j=0}^J\bigl(\log K_{L_j}+d\bigr)
    &=
    O\left(
        d\sum_{j=0}^J
        \left(\log\left(1+\frac{L_j}{d}\right)+1\right)
      \right)\\
    &=O(d\,2^J).
\end{aligned}
$$
The last equality uses \(L_0=d\) and
\(\log(1+L_j/d)\le(1+2^{j-1})\log2\) for \(j\ge1\).

If \(J\ge2\), reaching epoch \(J\) requires completing
epoch \(J-1\), so
$$
    T\ge L_{J-1}=d\,2^{2^{J-2}}.
$$
Hence \(d\,2^J=O(d\log(1+T/d))\).
For \(J=1\), the same bound follows from \(T>d\).

Sum the prefix bounds over the completed epochs and the
observed part of the final epoch. Each observed round
contributes its selection error exactly once, so
$$
    M_T^{\mathrm{gen}}(\Gcal_{\mathrm{real}})
    \le c_{\mathrm r}\,d\log\left(1+\frac Td\right)
       +\frac{E_T}{2\log(3/2)}.
$$
Together with the agnostic bound, this proves
Theorem~\ref{thm:weak-generation} for \(d\ge1\).

\paragraph{When \(C=1\).}
The condition \(M_1^{\mathrm{pred}}(\Acal)<1\) means that
\(\Acal\)'s initial prediction agrees with every \(h\in\Hcal\)
at every point. Without updating \(\Acal\), use exact selection
to output a fresh point with prediction \(1\); such a point
exists by the UUS assumption. Every output is
therefore valid under every comparator, giving zero realizable
mistakes and zero worst-case agnostic regret.

\section{Proposal Labels Across Selection Rules}
\label{app:proposal-label}

The reduction analyzed in Theorem~\ref{thm:two-copy} assigns constructed
label \(0\) to the generated proposal and label \(1\) to the positive
demonstration. We test whether this asymmetric labeling is important by
repeating every proposal-selection experiment with proposal label \(1\).

We change only the proposal label. The demonstration continues to
receive label \(1\), and we retain the same two-copy assignment rule,
data splits, demonstration order, training budget, and evaluation
procedure. Tables~\ref{tab:proposal-label-nas}
and~\ref{tab:proposal-label-protein} report the online and held-out
results separately for every predictor.

\begin{table*}[htbp]
\centering
\small
\setlength{\tabcolsep}{5pt}
\begin{tabular}{llrrrr}
\toprule
& & \multicolumn{2}{c}{Proposal label \(0\)}
& \multicolumn{2}{c}{Proposal label \(1\)} \\
Predictor
& Selection rule
& Online (\%) & Held-out / 100
& Online (\%) & Held-out / 100 \\
\midrule

Logistic regression
& Maximum
& \textbf{64.7} & 58.5
& \textbf{43.8} & 52.5 \\
& Near maximum
& \cellcolor{oursblue}45.9
& \cellcolor{oursblue}\textbf{88.3}
& \textbf{21.9} & 71.8 \\
& Closest to \(0.5\)
& \textbf{46.2} & \textbf{89.1}
& 4.9 & \textbf{80.5} \\
& Closest to median
& 15.3 & 75.3
& 17.4 & 75.6 \\
& Minimum
& 8.0 & 72.0
& 4.9 & \textbf{80.5} \\
\midrule

Naive Bayes
& Maximum
& \textbf{54.6} & 43.0
& \textbf{62.4} & \textbf{71.8} \\
& Near maximum
& \cellcolor{oursblue}\textbf{40.3}
& \cellcolor{oursblue}\textbf{74.7}
& \textbf{59.2} & \textbf{73.2} \\
& Closest to \(0.5\)
& 37.9 & 66.5
& 17.8 & 66.5 \\
& Closest to median
& 15.8 & \textbf{69.7}
& 14.0 & 69.8 \\
& Minimum
& 7.0 & 64.6
& 10.4 & 53.3 \\
\midrule

Kernel perceptron
& Maximum
& \textbf{67.7} & 68.9
& \textbf{28.4} & \textbf{34.0} \\
& Near maximum
& \cellcolor{oursblue}\textbf{50.7}
& \cellcolor{oursblue}\textbf{77.5}
& \textbf{21.9} & 33.7 \\
& Closest to \(0.5\)
& 49.0 & \textbf{84.3}
& 18.6 & \textbf{34.0} \\
& Closest to median
& 13.9 & 69.4
& 20.6 & \textbf{34.0} \\
& Minimum
& 7.0 & 59.0
& 18.6 & \textbf{34.0} \\
\midrule

Neural network
& Maximum
& \textbf{38.2} & 39.6
& \textbf{34.9} & \textbf{41.9} \\
& Near maximum
& \cellcolor{oursblue}34.7
& \cellcolor{oursblue}\textbf{68.0}
& 21.9 & \textbf{39.7} \\
& Closest to \(0.5\)
& \textbf{36.4} & \textbf{68.9}
& 11.8 & 39.0 \\
& Closest to median
& 15.3 & 67.0
& \textbf{22.3} & 39.4 \\
& Minimum
& 2.7 & 56.0
& 12.1 & 39.1 \\
\bottomrule
\end{tabular}
\caption{
Proposal-label ablation on NAS-Bench-201. Online is the percentage of
the 1,000 training proposals that belong to the target set. Held-out is
the number of positives among the final 100 test outputs. Results are
averaged over four target windows and all splits. Within each predictor
and column, the best and second-best results are bold, including ties.
The near-maximum results with proposal label \(0\), used in our main
experiments, are highlighted.
}
\label{tab:proposal-label-nas}
\end{table*}

\begin{table*}[htbp]
\centering
\small
\setlength{\tabcolsep}{5pt}
\begin{tabular}{llrrrr}
\toprule
& & \multicolumn{2}{c}{Proposal label \(0\)}
& \multicolumn{2}{c}{Proposal label \(1\)} \\
Predictor
& Selection rule
& Online (\%) & Held-out / 100
& Online (\%) & Held-out / 100 \\
\midrule

Logistic regression
& Maximum
& \textbf{54.0} & 53.3
& \textbf{64.1} & 73.8 \\
& Near maximum
& \cellcolor{oursblue}\textbf{39.0}
& \cellcolor{oursblue}\textbf{76.0}
& \textbf{39.6} & \textbf{75.8} \\
& Closest to \(0.5\)
& 20.9 & 74.7
& 4.4 & \textbf{74.9} \\
& Closest to median
& 9.7 & 74.4
& 12.2 & 74.3 \\
& Minimum
& 3.8 & \textbf{75.5}
& 4.2 & 73.9 \\
\midrule

Naive Bayes
& Maximum
& \textbf{43.5} & 34.0
& \textbf{46.7} & 59.4 \\
& Near maximum
& \cellcolor{oursblue}\textbf{23.6}
& \cellcolor{oursblue}\textbf{64.1}
& \textbf{40.8} & \textbf{60.5} \\
& Closest to \(0.5\)
& 20.8 & 61.0
& 19.2 & 56.5 \\
& Closest to median
& 16.7 & \textbf{62.0}
& 13.3 & \textbf{65.5} \\
& Minimum
& 11.3 & 47.9
& 22.5 & 33.5 \\
\midrule

Kernel perceptron
& Maximum
& \textbf{56.2} & 67.9
& \textbf{23.5} & \textbf{30.6} \\
& Near maximum
& \cellcolor{oursblue}\textbf{45.3}
& \cellcolor{oursblue}\textbf{69.2}
& \textbf{19.2} & \textbf{31.0} \\
& Closest to \(0.5\)
& 43.9 & \textbf{76.4}
& 18.9 & \textbf{30.6} \\
& Closest to median
& 10.8 & 68.0
& 18.4 & \textbf{30.6} \\
& Minimum
& 6.0 & 46.5
& 18.9 & \textbf{30.6} \\
\midrule

Neural network
& Maximum
& \textbf{30.8} & 32.5
& \textbf{22.5} & 28.8 \\
& Near maximum
& \cellcolor{oursblue}23.3
& \cellcolor{oursblue}\textbf{65.1}
& 19.2 & \textbf{29.7} \\
& Closest to \(0.5\)
& \textbf{23.8} & \textbf{69.0}
& 15.1 & 28.5 \\
& Closest to median
& 18.1 & 55.0
& \textbf{20.0} & \textbf{30.4} \\
& Minimum
& 2.4 & 29.7
& 15.1 & 28.5 \\
\bottomrule
\end{tabular}
\caption{
Proposal-label ablation on fluorescent proteins. Online is the
percentage of the 1,000 training proposals that belong to the target
set. Held-out is the number of positives among the final 100 test
outputs. Results are averaged over four target windows and all splits.
Within each predictor and column, the best and second-best results are
bold, including ties. The near-maximum results with proposal label
\(0\), used in our main experiments, are highlighted.
}
\label{tab:proposal-label-protein}
\end{table*}

Changing the proposal label to \(1\) generally reduces held-out
performance. Under the near-maximum rule used in our main experiments,
it reduces performance for every predictor on both tasks. The effect is
particularly large for the kernel perceptron and neural network.

The effect nevertheless depends on the selection rule and predictor.
Under maximum selection, proposal label \(1\) substantially improves
logistic regression and Naive Bayes on proteins, as well as Naive Bayes
on NAS. These results show that the gain from our
reduction does not arise merely from performing an additional update.
Characterizing when a proposal should instead receive label \(1\)
remains an interesting open problem.

\section{Additional Details for the Case Study}
\label{app:application-details}

\paragraph{Dataset, species selection, and spatial splitting.}
We use GeoPlant~\citep{picek2024geoplant}, a European-scale dataset for spatial plant-species prediction containing presence-only occurrence records, presence--absence surveys, and environmental and remote-sensing modalities. We evaluate on the 20 anonymized species that satisfy the eligibility requirement of having at least 500 distinct demonstration cells in each of the three prescribed data splits (their IDs are listed in Table~\ref{tab:geoplant-all-species}). Accordingly, this benchmark forms a complete eligible evaluation set rather than a random sample of all species in GeoPlant.

To prevent spatial leakage, we partition the study region into geographic cells and assign cells---rather than individual records---to disjoint pretraining (50\%), online-demonstration (25\%), and evaluation (25\%) partitions. All observations within a given cell remain in the same partition.

\paragraph{Models and training protocol.}
For the predictor-based methods, we adopt the ResidualFCNet architecture from Spatial Implicit Neural Representations (SINR)~\citep{cole2023sinr}. We train this architecture from scratch for each species on the pretraining partition rather than using globally pretrained SINR weights. Pretraining runs for 30 epochs using presence records paired with randomly sampled background locations under the SINR presence-background objective~\citep{cole2023sinr}; these background locations act as pseudo-negatives rather than confirmed absences. After pretraining, we freeze the feature encoder and compare three protocols over 500 sequential positive demonstrations:
\begin{itemize}
    \item \textbf{Frozen:} makes no updates after pretraining.
    \item \textbf{Positive-only:} updates a single prediction head on each demonstration with label \(1\).
    \item \textbf{Ours (two-copy reduction):} maintains two copies of the prediction head, assigning constructed label \(0\) to its self-generated proposal and label \(1\) to the observed demonstration at each round.
\end{itemize}

Because we are not aware of an established generative model tailored specifically to this presence-only species-location task, we compare against four general-purpose density baselines: RealNVP~\citep{dinh2017realnvp}, Masked Autoregressive Flow (MAF)~\citep{papamakarios2017maf}, a denoising diffusion model~\citep{ho2020ddpm}, and kernel density estimation (KDE)~\citep{silverman1986density}. All four baselines receive the exact same pretraining presence records and 500 online positive demonstrations as the predictor-based methods. RealNVP, MAF, and the diffusion model are first pretrained from scratch for 30 epochs on the pretraining partition (via maximum likelihood for RealNVP and MAF, and standard denoising score matching for diffusion) and then updated once on each incoming positive demonstration. KDE is fitted to the union of the pretraining presence records and the 500 demonstrations.

\paragraph{Proposal search and candidate generation.}
Because the SINR score is defined over continuous geographic coordinates, online proposals are obtained via gradient-based search. At each round \(t\), we draw 256 feasible starting locations, retain the top eight by current predictor score, and run 20 steps of gradient ascent on the predictor score while constraining each iterate to remain within its geographic cell. Letting \(M_t\) denote the maximum score found, our reduction samples uniformly from the searched candidates whose scores are at least \(M_t - 0.25/\sqrt{t}\).

After the 500-round online phase, every method generates ten final locations in the held-out region subject to the same geographic mask and a minimum pairwise separation of 25\,km. Predictor-based methods select high-scoring locations via the search procedure above, whereas the generative baselines sample from their learned densities under the same mask and spacing constraints.

\begin{figure*}[t]
    \centering
    \includegraphics[width=0.88\textwidth]{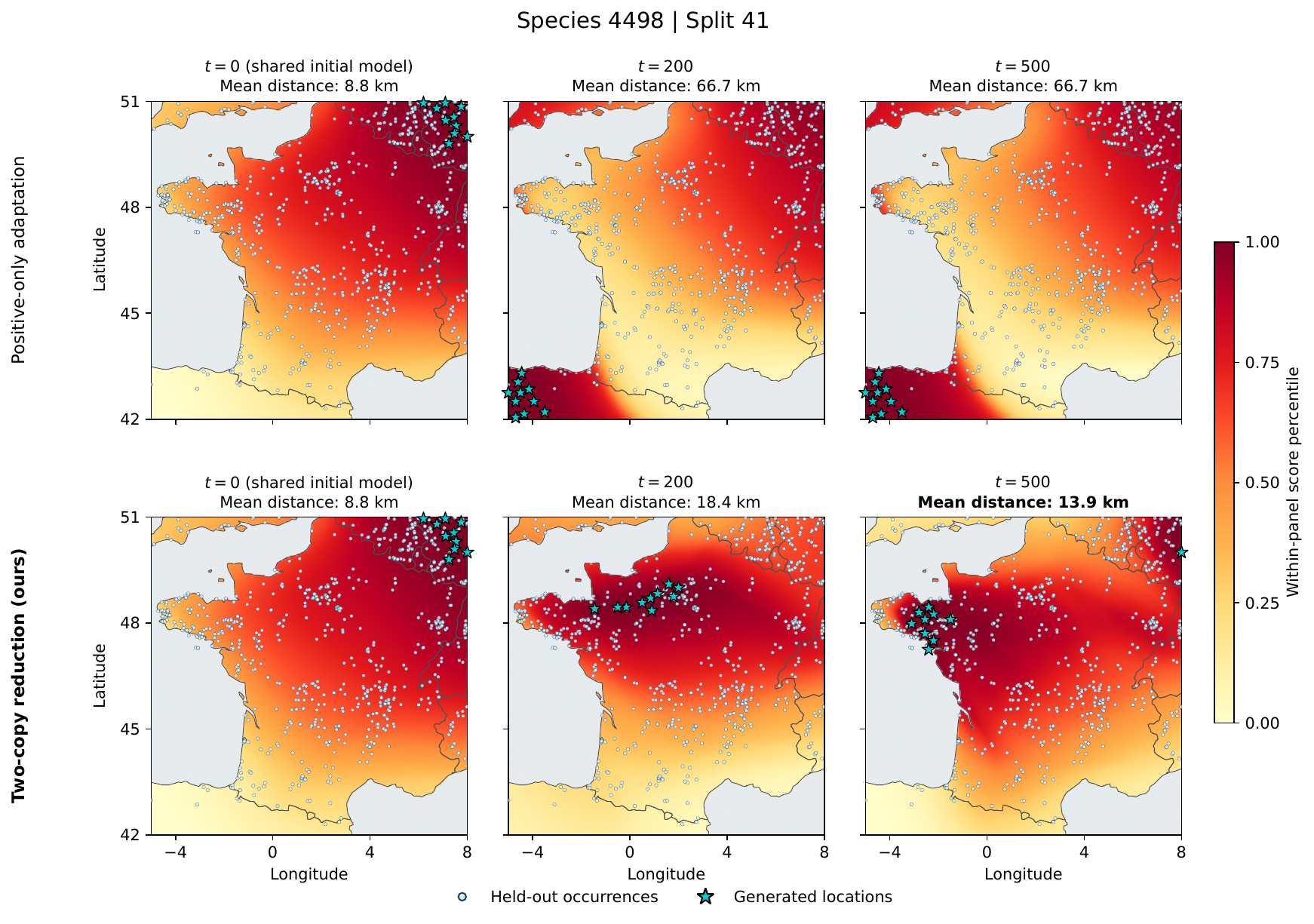}
    \caption{
    Spatial evolution for species 4498 on split 41, using the same visualization convention as Figure~\ref{fig:species_7324}.
    Here, the initial predictor already generates locations close to held-out occurrences, achieving a mean distance of \(8.8\)\,km. Positive-only adaptation shifts outputs toward the southwestern boundary and degrades the mean distance to \(66.7\)\,km. Our reduction largely prevents this deterioration, maintaining \(13.9\)\,km after \(500\) positive demonstrations, although it does not improve upon the initially accurate predictor. This case illustrates protection against adaptation-induced drift, complementing the initially biased predictor shown in Figure~\ref{fig:species_7324}. This split was selected for diagnostic illustration.
    }
    \label{fig:species_4498}
\end{figure*}

\paragraph{Evaluation metric and full results.}
Held-out records from the evaluation cells are used only after all generated locations are fixed. For a given species and split, let \(G = \{g_1, \ldots, g_{10}\}\) be the ten generated locations and \(H\) the held-out occurrences. We score \(G\) by its mean distance to the nearest held-out record,
\[
D(G, H) = \frac{1}{10} \sum_{j=1}^{10} \min_{h \in H} d_{\mathrm{geo}}(g_j, h),
\]
where \(d_{\mathrm{geo}}\) is geodesic distance in kilometers, and average over the three random splits. Table~\ref{tab:geoplant-all-species} gives the results for all 20 species. Figure~\ref{fig:species_4498} shows species 4498 as an example of the second failure mode, where background calibration drifts on an initially accurate predictor.

\begin{table*}[t]
\centering
\small
\setlength{\tabcolsep}{6pt}
\begin{tabular}{lrrrrrrr}
\toprule
Species ID
& Frozen
& Positive-only
& \cellcolor{oursblue}\textbf{Ours}
& RealNVP
& MAF
& Diffusion
& KDE \\
\midrule
130  & \textbf{15.26} & 23.90 & \cellcolor{oursblue}\textbf{17.58} & 19.58 & 22.07 & 32.01 & 35.12 \\
515  & \textbf{12.73} & 34.05 & \cellcolor{oursblue}31.20 & 24.85 & \textbf{21.57} & 28.95 & 28.67 \\
848  & \textbf{7.40}  & \textbf{7.98} & \cellcolor{oursblue}22.11 & 24.97 & 31.47 & 24.94 & 19.84 \\
1706 & \textbf{13.79} & 16.80 & \cellcolor{oursblue}\textbf{13.23} & 15.59 & 18.09 & 19.79 & 17.82 \\
2320 & \textbf{15.74} & 17.39 & \cellcolor{oursblue}18.07 & 18.98 & 22.60 & 35.59 & \textbf{17.39} \\
3061 & \textbf{14.03} & 17.97 & \cellcolor{oursblue}15.07 & 18.34 & \textbf{14.89} & 29.30 & 16.32 \\
3435 & 22.68 & 51.08 & \cellcolor{oursblue}\textbf{14.78} & 15.77 & 23.62 & 31.04 & \textbf{15.26} \\
3457 & 34.99 & 62.79 & \cellcolor{oursblue}26.36 & 22.62 & \textbf{19.07} & 26.85 & \textbf{17.52} \\
3840 & 18.29 & 22.21 & \cellcolor{oursblue}\textbf{18.12} & \textbf{13.91} & 22.06 & 26.07 & 19.03 \\
4122 & 32.74 & 34.21 & \cellcolor{oursblue}21.16 & \textbf{18.29} & 24.81 & 28.22 & \textbf{17.18} \\
4364 & 32.97 & 37.02 & \cellcolor{oursblue}22.82 & \textbf{21.28} & 24.27 & 31.01 & \textbf{19.63} \\
4370 & 55.24 & 81.20 & \cellcolor{oursblue}\textbf{16.10} & 28.75 & \textbf{25.68} & 30.43 & 33.83 \\
4498 & \textbf{11.43} & 65.60 & \cellcolor{oursblue}\textbf{14.24} & 18.77 & 22.10 & 33.14 & 23.35 \\
5087 & 25.85 & 19.91 & \cellcolor{oursblue}\textbf{18.94} & 22.65 & 23.18 & 23.58 & \textbf{19.54} \\
6135 & 17.17 & 22.89 & \cellcolor{oursblue}\textbf{10.87} & \textbf{15.70} & 19.58 & 40.40 & 18.52 \\
6568 & \textbf{9.88}  & 25.08 & \cellcolor{oursblue}\textbf{14.80} & 26.28 & 24.10 & 27.17 & 20.88 \\
6685 & 46.97 & 53.84 & \cellcolor{oursblue}22.19 & \textbf{18.57} & 27.87 & \textbf{19.65} & 22.54 \\
7324 & 46.82 & 90.08 & \cellcolor{oursblue}18.91 & \textbf{17.74} & 22.23 & 29.04 & \textbf{18.60} \\
9299 & \textbf{12.28} & 24.40 & \cellcolor{oursblue}\textbf{13.87} & 24.71 & 18.41 & 22.63 & 19.87 \\
9904 & 27.21 & 27.87 & \cellcolor{oursblue}28.77 & 24.10 & \textbf{19.51} & 26.86 & \textbf{18.81} \\
\midrule
Mean & 23.67 & 36.81 & \cellcolor{oursblue}\textbf{18.96} & \textbf{20.57} & 22.36 & 28.33 & 20.99 \\
\bottomrule
\end{tabular}
\caption{
Per-species results for species-location generation across all 20 eligible species.
Entries report mean nearest-held-out-occurrence geodesic distance in kilometers, averaged over three splits (lower is better). The final row reports the equally weighted average across the 20 species. The best and second-best methods in each row are bold, using rankings computed before rounding; our two-copy reduction is highlighted. For species 2320, KDE and positive-only adaptation both round to 17.39\,km, with KDE achieving the smaller unrounded distance.
}
\label{tab:geoplant-all-species}
\end{table*}

\paragraph{Comparison to Full Offline Retraining}
We also compared against retrain SINR from scratch on all observed species--cell pairs
in the combined 75\% non-evaluation region, using the original
presence--background objective and training configuration.
This reference uses more positive data (approximately 1,762
vs.\ 1,668 distinct species--cell pairs on average) and random
background examples throughout retraining.
Both methods use the same splits, search procedure, and evaluation:
ten generated locations separated by at least \(25\,\mathrm{km}\).

\begin{table*}[t]
\centering
\footnotesize
\setlength{\tabcolsep}{3.5pt}
\renewcommand{\arraystretch}{0.95}

\begin{tabular}{lrrrrrrrrrr}
\toprule
Species ID
& 130 & 515 & 848 & 1706 & 2320
& 3061 & 3435 & 3457 & 3840 & 4122 \\
\midrule
Ours
& 17.58 & 31.20 & 22.11 & \textbf{13.23} & \textbf{18.07}
& \textbf{15.07} & 14.78 & 26.36 & 18.12 & 21.16 \\
Full offline
& \textbf{15.54} & \textbf{19.74} & \textbf{6.19} & 13.49 & 19.29
& 17.05 & \textbf{13.48} & \textbf{10.21} & \textbf{15.22}
& \textbf{20.96} \\
\midrule
Species ID
& 4364 & 4370 & 4498 & 5087 & 6135
& 6568 & 6685 & 7324 & 9299 & 9904 \\
\midrule
Ours
& 22.82 & \textbf{16.10} & 14.24 & \textbf{18.94}
& \textbf{10.87}
& 14.80 & 22.19 & 18.91 & 13.87 & 28.77 \\
Full offline
& \textbf{15.43} & 42.81 & \textbf{11.17} & 31.09 & 11.55
& \textbf{14.59} & \textbf{15.16} & \textbf{14.12}
& \textbf{13.57} & \textbf{13.67} \\
\bottomrule
\end{tabular}

\vspace{4pt}

\begin{tabular}{lccc}
\toprule
Method
& Mean \(\pm\) SE \(\downarrow\)
& Maximum \(\downarrow\)
& Pairwise wins (/20) \(\uparrow\) \\
\midrule
Ours
& \(18.96 \pm 1.20\)
& \textbf{31.20}
& 6 \\
Full offline
& \(\mathbf{16.72} \pm 1.77\)
& 42.81
& \textbf{14} \\
\bottomrule
\end{tabular}

\caption{
Comparison with full offline retraining.
Distances are in kilometers (lower is better), averaged over
three splits per species. Summary statistics are computed across
the 20 species-level averages. Better results are bold.
}
\label{tab:geoplant-offline}
\end{table*}

As shown in Table~\ref{tab:geoplant-offline}, full offline retraining
performs better on average, whereas our reduction achieves a lower
maximum species-level distance (\(31.20\) vs.\ \(42.81\,\mathrm{km}\)).
This suggests robustness to some severe failures, despite using less information and updating only the prediction heads.
\end{document}